\documentclass{article}
\usepackage[T1]{fontenc}
\usepackage{microtype}
\usepackage{graphicx}
\usepackage{subcaption}
\usepackage{booktabs}
\usepackage{xcolor}
\usepackage{colortbl}
\definecolor{ourrow}{gray}{0.92} %
\usepackage{tikz}
\usetikzlibrary{positioning,arrows.meta,patterns,fit,backgrounds,calc}
\usepackage{placeins}%
\usepackage{hyperref}

\usepackage[preprint]{icml2027}
\usepackage{amsmath}
\usepackage{amssymb}
\usepackage{mathtools}
\usepackage{amsthm}
\usepackage{amsfonts}
\usepackage[capitalize,noabbrev]{cleveref}
\crefname{section}{Sec.}{Secs.}\crefname{subsection}{Sec.}{Secs.}\crefname{subsubsection}{Sec.}{Secs.}
\crefname{appendix}{Appendix}{Appendices}\crefname{subappendix}{Appendix}{Appendices}\crefname{subsubappendix}{Appendix}{Appendices}
\crefname{figure}{Fig.}{Figs.}\crefname{table}{Table}{Tables}
\Crefname{section}{Section}{Sections}\Crefname{subsection}{Section}{Sections}\Crefname{subsubsection}{Section}{Sections}
\Crefname{appendix}{Appendix}{Appendices}\Crefname{subappendix}{Appendix}{Appendices}\Crefname{subsubappendix}{Appendix}{Appendices}
\Crefname{figure}{Figure}{Figures}\Crefname{table}{Table}{Tables}

\newcommand{\pithree}{$\pi^3$}
\newcommand{\ours}{Odo3R}
\newcommand{\mapaodo}{MapAnything {\scriptsize(w/ odometry)}}
\newcommand{\wmodo}{WorldMirror {\scriptsize(w/ odometry)}}
\newcommand{\oursOn}[1]{\ours{}\,(#1)}
\newcommand{\twins}{HM3D-Twins}
\newcommand{\hoteltwins}{HotelTwins}
\newcommand{\hotelreal}{HotelTwins-Real}
\newcommand{\hotelsim}{HotelTwins-Sim}
\newcommand{\lamarlong}{LaMAR-Long}
\newcommand{\hmnatural}{HM3D-Natural}
\newcommand{\Cadj}{E_{\mathrm{adj}}}
\newcommand{\Crev}{E_{\mathrm{rev}}}
\newcommand{\Tvo}{\mathbf{T}^{\mathrm{VO}}}
\newcommand{\Lpose}{\mathcal{L}_{\mathrm{pose}}}
\newcommand{\Ldepth}{\mathcal{L}_{\mathrm{depth}}}
\newcommand{\Lanchor}{\mathcal{L}_{\mathrm{anchor}}}
\newcommand{\Lcons}{\mathcal{L}_{\mathrm{cons}}}
\AtBeginDocument{\widowpenalty=150 \clubpenalty=150 \displaywidowpenalty=50 }
\icmltitlerunning{Separating Look-Alike Places and Aligning Revisits in Feed-Forward 3D Reconstruction}
\hypersetup{pdfsubject={}}
\renewcommand{\today}{December 29, 2026}
\begin{document}
\twocolumn[
  \icmltitle{Separating Look-Alike Places and Aligning Revisits\\ in Feed-Forward 3D Reconstruction}%
  \icmlsetsymbol{equal}{*}
  \begin{icmlauthorlist}
    \icmlauthor{Yi Huang}{}
    \icmlauthor{Yao Zhu}{}
  \end{icmlauthorlist}
  \icmlkeywords{3D reconstruction, visual odometry, perceptual aliasing, feed-forward models, look-alike places}
  \vskip 0.25in
  \begin{center}
{\includegraphics[width=\textwidth]{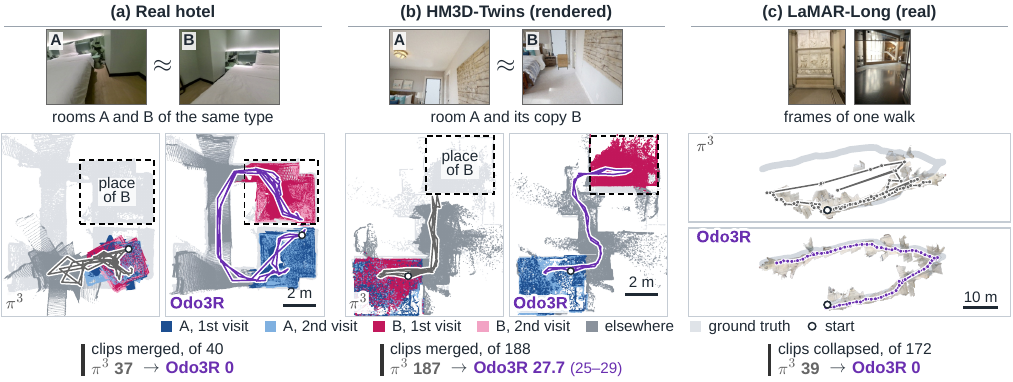}}
\captionof{figure}{\textbf{From sparse keyframes read without order, \pithree{} reconstructs look-alike rooms on top of each other (a, b) and collapses a long walk (c); on these clips, \ours{} does neither.} The camera walks from room A into its look-alike B and back (a, b), then into B again (a); colours mark the room a point truly belongs to. Ground truth in (a) is an RGB-D SLAM map. \ours{}: mean of three runs.}
\label{fig:teaser}
\end{center}
\vskip 0.05in
]
\makeatletter\global\icml@noticeprintedtrue
{\let\thefootnote\relax\footnotetext{\hspace*{-\footnotesep}\Notice@String}}\makeatother
\begin{abstract}
Robots and augmented reality systems need 3D maps that keep distinct places separate and align multiple visits to the same place.
These goals are difficult to achieve in environments with repeated layouts, such as hotels with nearly identical rooms.
Feed-forward reconstruction models that associate frames by appearance can merge distinct rooms even when given every video frame.
Visual odometry can distinguish those rooms by tracking motion between them, but accumulated drift can misalign repeated visits to the same room.
We introduce \ours{}, an \textbf{Odo}metry-guided method for feed-forward \textbf{3}D \textbf{R}econstruction that learns to reconcile these cues.
We estimate visual odometry on overlapping windows of consecutive frames using the frozen feed-forward model \pithree{} and chain the local trajectories through shared frames.
Trainable pose-injection blocks incorporate scale-normalized relative odometry poses into global attention over sparse keyframes.
We train the blocks on sequences that expose both types of conflict: visually similar rooms that odometry places apart, and revisits that odometry fails to align.
Given sparse keyframes and their odometry poses, the resulting model predicts camera poses and dense point maps in one forward pass.
Furthermore, we introduce \hoteltwins{}, a pair of rendered and real hotel benchmarks that we will release with our rendered training hotels.
We measure joint success at separating rooms and aligning revisits on \hoteltwins{} and on \twins{} (rendered houses with copied rooms).
On \hotelreal{}, \ours{} raises the joint success AUC of its base model \pithree{} from 0.03 to 0.79.
\ours{} also generalizes across base models, improving joint success when applied to Pi3X, VGGT and MapAnything.%
\end{abstract}
\section{Introduction}
\label{sec:intro}
\begin{figure*}[t]
\centering
\includegraphics[width=\textwidth]{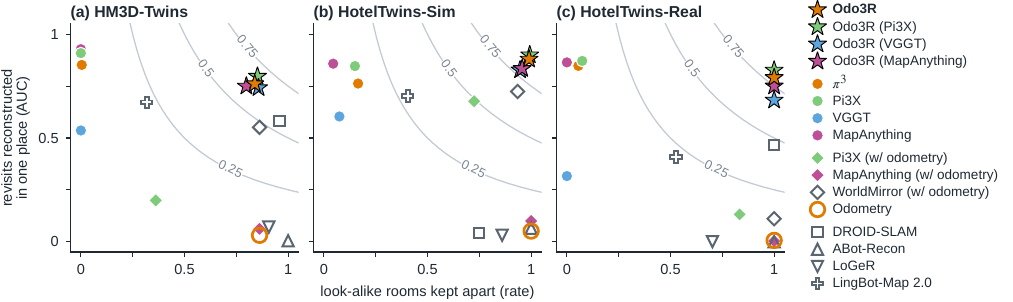}
\caption{\textbf{The two factors of the joint success rate}, averaged over the same houses or hotels as the AUC in \cref{tab:joint}. Grey curves mark equal products of the two; the AUC multiplies them within each house or hotel and differs from the product by at most 0.08. Stars are \ours{} on the four base models (means of three runs). Only \ours{} comes near the upper right corner in all three panels.}
\label{fig:sepvsrev}
\end{figure*}%
Robots and augmented reality devices need a correct map of their surroundings and their own position in it.
Feed-forward reconstruction networks~\citep{yang2025fast3r,wang2025vggt,wang2025pi3} recover dense point maps and camera poses from images in one transformer pass without feature matching, bundle adjustment or loop closure.
A long video rarely fits into one pass, so these models read sparse keyframes.
\pithree{}~\citep{wang2025pi3} is equivariant to the order of its input views, and VGGT~\citep{wang2025vggt} to that of all views but the first, which sets the reference frame.
Sparse keyframes discard the temporally dense information between them, and order equivariance the capture order.
Appearance is then the only cue relating distant keyframes, and where two places look alike, such as identical rooms along a hotel corridor, the network reconstructs them on top of each other (\cref{fig:teaser}).

More input alone does not prevent this.
\pithree{} and VGGT still merge look-alike rooms when they read every frame, and so does Pi3X~\citep{pi3x2025}, a release of \pithree{} that accepts camera poses, when it is given ground-truth poses (\cref{sec:separation}).
Most other models that accept poses, such as MapAnything~\citep{keetha2025mapanything}, follow them, errors included, and WorldMirror~\citep{liu2026worldmirror} corrects only small drifts.
Streaming models and SLAM systems keep the capture order, yet often still merge such places or duplicate revisited ones.

We focus on what these failures have in common, a conflict between two cues: appearance, and an odometry that follows the dense, ordered video.
The two fail in opposite places (\cref{fig:sepvsrev}): appearance misleads at look-alike places, and a drifting odometry misleads at revisits, where the same place is seen again later.

\begin{figure*}[t]
\centering
\includegraphics[width=\textwidth]{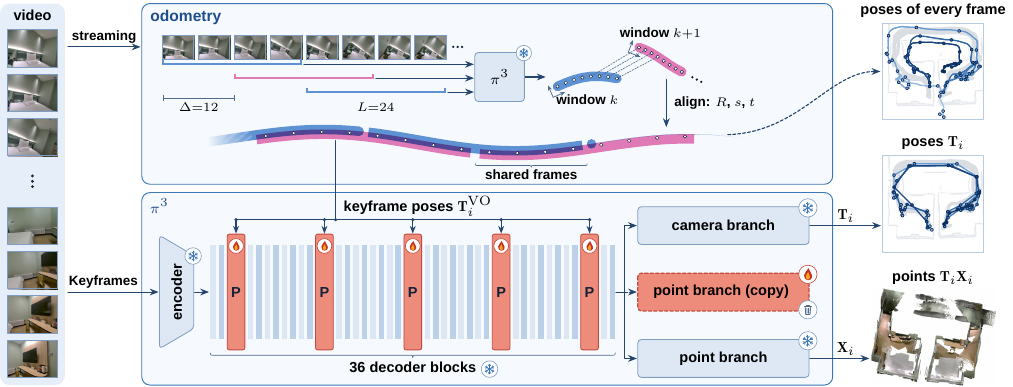}
\caption{\textbf{\ours{}, shown on \pithree{}.} While the video streams in, the odometry runs the frozen \pithree{} on overlapping windows and chains them through the frames they share. Its keyframe poses $\Tvo_i$ enter the frozen \pithree{} through five pose-injection blocks (P), and the camera and point branches return the poses $\mathbf{T}_i$ and points $\mathbf{X}_i$. Snowflakes mark frozen modules and flames trained ones; the trash can marks a copy of the point branch that is used only in training.}
\label{fig:method}
\vspace{6pt}%
\end{figure*}%
We present \ours{}, an \textbf{Odo}metry-guided method for feed-forward \textbf{3}D \textbf{R}econstruction, which teaches a model when to trust which cue (\cref{fig:method}).
A visual odometry, computed in real time by running \pithree{} on short windows of the dense video, summarizes what the sparse keyframes discard.
Pose-injection blocks with the architecture of those of Pi3X feed its poses into the model, whose own weights stay frozen.
We train these blocks on clips with look-alike places, revisits and a drifting odometry.

Pi3X already accepts poses, but it uses them far better after our training: with the same odometry, the AUC of its joint success, which requires look-alike places to stay apart and revisits to align, rises from 0.11 to 0.83 in real hotels.
\ours{} also helps on real long walks: \pithree{} \emph{collapses} 39 of 172 clips, placing their first and last thirds at less than half their true distance, and \ours{} none.

\paragraph{Contributions.}
(i)~We show that feed-forward models merge two look-alike places even when they read every frame, that a drifting odometry turns two visits to one place into two places, and that six existing models that accept poses do not resolve this conflict (\cref{app:poseinput}).
(ii)~We introduce \ours{}, which injects relative poses from a visual odometry of the dense video into the attention of a frozen feed-forward model. Training on clips where appearance and a drifting odometry disagree in both ways teaches the model to separate look-alike places and align revisits, and the same training works on \pithree{}, Pi3X, VGGT and MapAnything.
(iii)~We evaluate both goals with a joint success metric on \twins{} and on \hoteltwins{}, our new rendered and real hotel benchmarks. On \hotelreal{}, \ours{} raises the joint success AUC of \pithree{} from 0.03 to 0.79. We will release both \hoteltwins{} benchmarks, the rendered hotels used for training, and our code and models.
\section{Related Work}
\label{sec:related}
\paragraph{Feed-forward 3D reconstruction from video.}
Fast3R \citep{yang2025fast3r}, MUSt3R~\citep{cabon2025must3r}, VGGT~\citep{wang2025vggt} and \pithree{}~\citep{wang2025pi3} extend the point-map regression that DUSt3R~\citep{wang2024dust3r} and MASt3R~\citep{leroy2024mast3r} perform on image pairs to many views.
Longer videos are read as sparse keyframes or streamed through a memory, such as past features in Spann3R~\citep{wang2025spann3r}, a recurrent state in CUT3R~\citep{wang2025cut3r}, fast weights in LoGeR~\citep{zhang2026loger} and a few tokens per past frame in LingBot-Map~\citep{chen2026lingbotmap}.
LingBot-Map 2.0~\citep{lingbotmap2_2026} also re-processes keyframes with bidirectional attention to correct drift.
Other methods assemble local estimates: VGGT-Long~\citep{deng2026vggtlong} aligns overlapping chunks and closes loops, FFVO~\citep{shih2026ffvo} integrates poses decoded in local windows, and ABot-Recon~\citep{han2026abotrecon} chains adjacent-frame poses predicted from the last few frames.

\paragraph{Perceptual aliasing in 3D reconstruction.}
SLAM systems~\citep{murartal2017orbslam2,campos2021orbslam3,teed2021droid,murai2025mast3rslam,maggio2025vggtslam} close loops at recognized revisits, and perceptual aliasing, the confusion of different places that look alike~\citep{lowry2016vpr}, causes false loops.
These can be many and mutually consistent, as between symmetric rooms in CoSphere-SLAM~\citep{cosphere2026}, and the robust back end DC-GM~\citep{lajoie2019dcgm} models their correlation.
Structure from motion detects false matches between duplicate structures from point visibility~\citep{roberts2011duplicate,jiang2012seeing,wilson2013network,heinly2014correcting} or with a learned classifier of image pairs~\citep{cai2023doppelgangers,xiangli2025doppelgangerspp,chen2026xdg}.
Feed-forward SLAM systems verify loops by geometric overlap~\citep{slam3rv2_2026} or by scale~\citep{scale2026}.
Look-alike structure also misleads feed-forward models~\citep{bratulic2025geometric,chen2026hdvggt,shao2026mge}, which can merge distinct parts of a scene~\citep{pan2026globalsfm,li2026longtail}, and their depth follows appearance more than parallax~\citep{parallax2026,pictorialbias2026}.
These studies mostly use unordered images; a video also has an order, which our odometry turns into a second cue.

\paragraph{Feed-forward models with pose priors.}
Pow3R~\citep{jang2025pow3r}, MapAnything~\citep{keetha2025mapanything}, WorldMirror~\citep{liu2026worldmirror}, OmniVGGT~\citep{peng2026omnivggt}, G-CUT3R~\citep{khafizov2025gcut3r}, Depth Anything~3~\citep{lin2025da3} and Pi3X~\citep{pi3x2025} accept camera poses and other priors as optional inputs.
Pi3X has pose-injection blocks that encode poses with geometric transform attention~\citep{miyato2024gta}, which PRoPE~\citep{li2025prope} extends to intrinsics; ours have the same architecture.
\citet{zhou2026tco} treat priors as constraints and optimize the network at test time, and GeoPilot~\citep{geopilot2026} feeds the model's own poses into the global attention of a frozen \pithree{} without training.
Robust3R~\citep{robust3r2026} and VPGGT~\citep{wu2026vpggt} train with corrupted priors, whose pose errors are independent per frame or drift.
We train on long videos in which appearance and a drifting odometry disagree, to teach the model when to trust which.
\section{Method}
\label{sec:method}
\Cref{fig:method} shows \ours{} on \pithree{}.
We compute a visual odometry of the dense video, inject its keyframe poses into the attention of a feed-forward model with frozen weights, and train the injection blocks to correct its drift (\cref{app:impl}).

\subsection{Notation}
\label{sec:setting}
We take $S$ keyframes $\{I_i\}_{i=1}^S$ spaced uniformly over a video, with odometry poses $\{\Tvo_i\}$.
In one forward pass, \ours{} predicts their camera-to-world poses $\mathbf{T}_i$ and local point maps $\mathbf{X}_i$,
\begin{equation}
\{(\mathbf{T}_i,\mathbf{X}_i)\}_{i=1}^S=f\big(\{I_i\}_{i=1}^S,\{\Tvo_i\}_{i=1}^S\big),
\label{eq:io}
\end{equation}
and the reconstruction is $\{\mathbf{T}_i\mathbf{X}_i\}$; the base model takes only the images.
We describe \ours{} on \pithree{}~\citep{wang2025pi3}, whose training, unlike that of Pi3X, is published. \ours{} alone denotes this version, and versions on other base models carry their name, as in \oursOn{Pi3X}.
\pithree{} encodes each frame with DINOv2~\citep{oquab2024dinov2} and processes all frames with 36 \emph{decoder blocks} that alternate between frame-wise and global attention; a \emph{camera branch} (decoder and head) maps the resulting tokens to $\mathbf{T}_i$, and a \emph{point branch} maps them to $\mathbf{X}_i$.

\subsection{Odometry from the dense stream}
\label{sec:odom}
We run the frozen \pithree{} on windows of $L$ consecutive frames with a stride of $\Delta$ frames and attach each new window to the trajectory through shared frames; we call the result the \emph{odometry}.
The main configuration uses $S=64$, $L=24$ (2.4\,s at 10\,fps) and $\Delta=12$.
The odometry runs during recording, at 11.62\,fps on one RTX 4090; as \pithree{} itself computes it, \ours{} needs no other sensor, nor a second model to load or keep in memory.
It compares only frames within one window, so its errors are mostly drift and misjudged turns rather than confusion between look-alike places, and it does not recognize a revisit.

\subsection{Injecting the odometry into the frozen model}
\label{sec:inject}
We inject the odometry poses into the global attention of the frozen model, so that how strongly two keyframes attend to each other depends on both their appearance and their relative odometry pose.
To this end, we insert five pose-injection blocks with the architecture of those of Pi3X~\citep{pi3x2025} between the decoder blocks of \pithree{}.
Their heads use geometric transform attention~\citep{miyato2024gta}, in which the odometry enters only through the relative pose of two keyframes; as the poses are also normalized in scale, the coordinate frame and the arbitrary scale of the odometry do not matter.
The output layers of the blocks are initialized to zero, so training starts from \pithree{}, and every difference from it comes from our training.
The frozen camera and point branches decode the fused tokens into $\mathbf{T}_i$ and $\mathbf{X}_i$.
The blocks add 63.0M parameters.

\subsection{Training to correct a drifting odometry}
\label{sec:train}

\begin{figure}[t]
\centering
\includegraphics[width=\columnwidth]{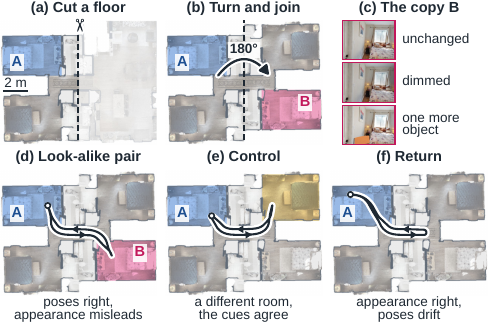}
\caption{\textbf{Copied rooms.} (a, b)~We cut a floor across a corridor and join the side with room A to its copy, turned by 180$^\circ$, which gives A a look-alike B. (c)~B is altered in some clips. (d--f)~Walks start and end in A; odometry poses and appearance disagree in (d) and (f).}
\label{fig:data}
\end{figure}

\paragraph{Training data with both conflicts.}
To learn which cue to trust, the blocks need clips in which the two disagree.
Our training clips therefore contain look-alike rooms and revisits, and each look-alike clip visits both rooms of its pair (an \emph{in-clip twin pair}); \cref{tab:data} lists all sources.

For \emph{copied rooms} (\cref{fig:data}), we cut a floor of an HM3D house~\citep{ramakrishnan2021hm3d} across a corridor and join one side to its copy, turned by 180$^\circ$, so that the copied room lies across the corridor, identical, dimmed, or with one more object.
Clips walk into the copied room and back, turn back in the corridor or, as controls, visit a different room.
\emph{Photoreal twins} are rendered from 3D Gaussian splats~\citep{kerbl2023gaussians} of ScanNet++ training scenes~\citep{yeshwanth2023scannetpp} along the real camera trajectories; a clip visits a room, a variant of it and often the first room again, with no frames between the rooms.
\emph{Hotel floors} are built in Blender by programs that an AI agent wrote, with online photos only as visual references; from a random seed, they lay out a corridor with two or three instances of one room model and a room of a different design.
Walks through HM3D houses and real ARKitScenes clips~\citep{baruch2021arkitscenes} preserve general performance.

\paragraph{Drifting odometry.}
Every training clip has a precomputed odometry, which drifts as it does at inference; between the rooms of the photoreal twins, it is the ground-truth relative pose with added drift.
On most rendered clips, we also add random drift and occasional tracking breaks and scale jumps (\cref{app:impl}).

\paragraph{A point branch for training only.}
The pose loss reaches the blocks through the frozen camera branch.
For depth and points, we train a copy of the point branch of \pithree{} with the blocks; it reads the fused tokens, carries the depth, point and anchor losses, and is discarded after training.
\ours{} decodes with the frozen point branch, whose point maps are smoother than the copy's on ScanNet++ and TUM RGB-D (\cref{app:onestage}).

\paragraph{Losses and training.}
The pose loss compares the relative poses of all keyframe pairs with the ground truth,
\begin{equation}
\Lpose=\sum_{i<j}w_{ij}\Big[\sqrt{e_{ij}^2+\epsilon^2}+\angle\big(\mathbf{R}_{ij},\mathbf{R}^{\ast}_{ij}\big)\Big],
\label{eq:pose}
\end{equation}
where $(\mathbf{R}_{ij},\mathbf{t}_{ij})=\mathbf{T}_i^{-1}\mathbf{T}_j$, $^{\ast}$ marks ground truth, $\angle$ is the geodesic angle, $\epsilon$ a small constant, and $e_{ij}=\|\kappa\,\mathbf{t}_{ij}-\mathbf{t}^{\ast}_{ij}\|/(\|\mathbf{t}^{\ast}_{ij}\|+1\,\mathrm{m})$ with a per-clip scale $\kappa$ from the depth of the frozen \pithree{}.
The weights $w_{ij}$ sum to one and are doubled for pairs in different rooms or on different visits to one room.
The depth and point losses compare the local point maps $\mathbf{X}$, here those of the copy, with the ground truth,
\begin{equation}
\begin{aligned}
\Ldepth&=\langle|\log(e^{\mu}z/z^{\ast})|\rangle,\\
\mathcal{L}_{\mathrm{xyz}}&=\langle\|e^{\mu}\mathbf{X}-\mathbf{X}^{\ast}\|_1/z^{\ast}\rangle,
\end{aligned}
\label{eq:depth}
\end{equation}
where $z$ is the depth of $\mathbf{X}$, $\langle\cdot\rangle$ averages over valid pixels, and $\mu$ is a per-clip median log scale; no gradient passes through $\kappa$ and $\mu$.
The anchor loss ties this depth to the depth $\tilde z$ of the frozen \pithree{},
\begin{equation}
\Lanchor=\langle|\log(z/\tilde z)|\rangle.
\label{eq:anchor}
\end{equation}
The consistency loss moves pixel $p$ of keyframe $a$ into keyframe $b$, $\mathbf{y}=\mathbf{T}_b^{-1}\mathbf{T}_a\mathbf{X}_a(p)$, for neighbouring and revisited keyframes, and compares its depth $y_z$ with the depth $z_b$ predicted at its image position $\mathbf{u}$,
\begin{equation}
\Lcons=\langle h(\log(y_z/z_b(\mathbf{u})))\rangle,
\label{eq:cons}
\end{equation}
where $h$ is a scaled Huber loss, the intrinsics follow from the points of the frozen \pithree{}, and occluded pixels are left out; with its points detached, it trains the poses only.
The overall training objective on rendered clips is
\begin{equation}
\begin{split}
\mathcal{L}={}&\Lpose+\lambda_d\Ldepth+\lambda_a\Lanchor\\
&+\lambda_c\Lcons+\lambda_x\mathcal{L}_{\mathrm{xyz}},
\end{split}
\label{eq:loss}
\end{equation}
with the weights of \cref{tab:hyper}. Every fourth step uses a real ARKitScenes clip with ARKit poses and LiDAR depth.

\paragraph{Other base models.}
With the same data, odometry and losses, \oursOn{Pi3X} trains the pose-injection blocks of Pi3X from its weights, without a copy of the point branch, and \oursOn{VGGT} and \oursOn{MapAnything} add our blocks to these frozen models. All read the odometry of \cref{sec:odom}.
\section{Experiments}
\label{sec:exp}
\begin{table}[t]
\caption{\textbf{Joint success on the benchmarks with look-alike rooms.} AUC averages the rate over tolerances up to 50\,cm; ATE is the median in \% of the path length. Bold and underline mark the best two values; italic rows are references. The last group is ours. DROID-SLAM, WorldMirror and all MapAnything rows read intrinsics.}
\label{tab:joint}
\centering\footnotesize\setlength{\tabcolsep}{1.4pt}
\begin{tabular}{lcccccc}
\toprule
 & \multicolumn{2}{c}{\scriptsize \twins{}} & \multicolumn{4}{c}{\scriptsize \hoteltwins{}} \\
 & \multicolumn{2}{c}{\scriptsize (29 houses)} & \multicolumn{2}{c}{\scriptsize Sim (50 hotels)} & \multicolumn{2}{c}{\scriptsize Real (6 hotels)} \\
\cmidrule(lr){2-3}\cmidrule(lr){4-5}\cmidrule(l){6-7}
Method & {\scriptsize AUC$\uparrow$} & {\scriptsize ATE$\downarrow$} & {\scriptsize AUC$\uparrow$} & {\scriptsize ATE$\downarrow$} & {\scriptsize AUC$\uparrow$} & {\scriptsize ATE$\downarrow$} \\
\midrule
\pithree{} & 0.00 & 11.10 & 0.14 & 10.04 & 0.03 & 8.94 \\
Pi3X & 0.00 & 11.19 & 0.13 & 9.47 & 0.05 & 7.87 \\
VGGT & 0.00 & 11.03 & 0.04 & 13.24 & 0.00 & 9.19 \\
MapAnything & 0.00 & 11.14 & 0.04 & 10.34 & 0.00 & 9.30 \\
Pi3X {\scriptsize(w/ odometry)} & 0.12 & 8.69 & 0.50 & 1.35 & 0.11 & 1.67 \\
\mapaodo{} & 0.06 & 1.40 & 0.10 & 1.37 & 0.00 & 1.50 \\
\wmodo{} & 0.54 & 0.86 & 0.67 & 1.17 & 0.11 & 1.44 \\
\midrule
\textit{\pithree{}, all frames} & \textit{0.01} & \textit{11.22} & \textit{0.13} & \textit{9.87} & \textit{0.03} & \textit{8.70} \\
\textit{Odometry} & \textit{0.03} & \textit{1.39} & \textit{0.05} & \textit{1.22} & \textit{0.01} & \textit{1.51} \\
\textit{Pi3X {\scriptsize(w/ GT poses)}} & \textit{0.17} & \textit{9.49} & \textit{0.62} & \textit{0.90} & \textit{0.48} & \textit{1.25} \\
\midrule
DROID-SLAM & 0.57 & \textbf{0.13} & 0.04 & 8.79 & 0.47 & \textbf{0.29} \\
ABot-Recon & 0.00 & 1.33 & 0.06 & 1.23 & 0.00 & 1.44 \\
\quad w/ loop closure & 0.00 & 1.52 & 0.07 & 1.39 & 0.00 & 1.37 \\
LoGeR & 0.07 & 0.84 & 0.03 & 2.88 & 0.00 & 2.76 \\
LingBot-Map 2.0 & 0.18 & 10.07 & 0.28 & 4.05 & 0.26 & 6.01 \\
\midrule
\rowcolor{ourrow} \ours{} & \underline{0.72} & 0.22 & \underline{0.87} & \underline{0.23} & \underline{0.79} & 0.87 \\
\rowcolor{ourrow} \oursOn{Pi3X} & \textbf{0.76} & \underline{0.17} & \textbf{0.90} & \textbf{0.20} & \textbf{0.83} & \underline{0.57} \\
\rowcolor{ourrow} \oursOn{VGGT} & 0.67 & 0.77 & 0.78 & 0.67 & 0.68 & 1.49 \\
\rowcolor{ourrow} \oursOn{MapAnything} & 0.65 & 0.81 & 0.80 & 0.61 & 0.75 & 0.99 \\
\bottomrule
\end{tabular}
\end{table}%
\begin{table}[t]
\caption{\textbf{Naturally similar rooms, long walks and real returns.} \hmnatural{} clips merged (of 54), \lamarlong{} clips collapsed (of 172), and median ghosting on LaMAR returns in cm. \Cref{tab:bases,tab:systems} add other base models and systems.}
\label{tab:merge}
\centering\footnotesize\setlength{\tabcolsep}{3.5pt}
\begin{tabular}{lccc}
\toprule
 & HM3D- & LaMAR- & LaMAR \\
 & Natural & Long & returns \\
Method & {\scriptsize Merged$\downarrow$} & {\scriptsize Collapsed$\downarrow$} & {\scriptsize Ghost$\downarrow$} \\
\midrule
\pithree{} & 10 & 39 & 18.1 \\
Pi3X & 4 & 34 & 13.4 \\
Pi3X (w/ odometry) & \textbf{0} & \textbf{0} & 62.2 \\
MapAnything (w/ odometry) & \textbf{0} & \textbf{0} & 192.1 \\
\midrule
\textit{Odometry} & \textit{0} & \textit{0} & \textit{172.0} \\
\midrule
\rowcolor{ourrow} \ours{} & \textbf{0} & \textbf{0} & \textbf{8.9} \\
\bottomrule
\end{tabular}
\end{table}%

\begin{figure*}[t]
\centering
\includegraphics[width=\textwidth]{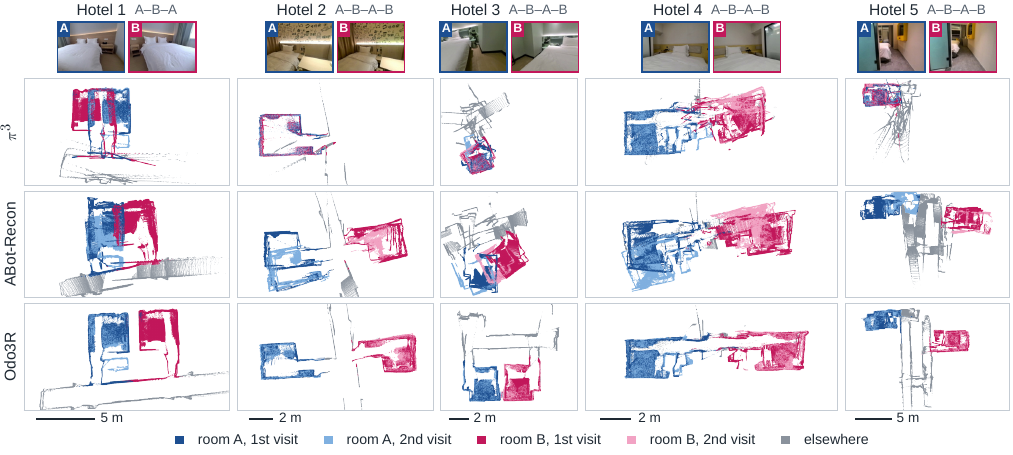}
\caption{\textbf{One clip from each of five real hotels: \pithree{} merges the two rooms in most, ABot-Recon duplicates the revisited room, and \ours{} does neither.} Top views; \cref{fig:hotelcolor} marks the true place of room B, and \cref{app:qual} shows more recordings. Colours mark the room of a point: blue on magenta means merged rooms, light beside dark points a displaced second visit. \ours{} is its median run.}
\label{fig:hotelpc}
\end{figure*}
\subsection{Setup}
\label{sec:setup}
\paragraph{Benchmarks.}
We introduce \emph{\hoteltwins{}}, two hotel benchmarks with look-alike rooms and revisits.

\emph{\hotelreal{}} was recorded with an RGB-D camera in six real hotels.
In each hotel, we recorded walks between two look-alike rooms, which we call A and B.
The benchmark has 40 clips that visit both rooms, taken from 13 recordings as whole walks or parts of longer ones, and 6 walks that leave a room and return to it.
Methods receive only the colour stream, some also the camera intrinsics, and a reconstruction by DROID-SLAM from colour and depth serves as the reference and ground truth (\cref{app:hotels}).

\emph{\hotelsim{}} has 50 rendered hotels, each with three copies of one room.
An AI agent built them in Blender. It is newer than the one that built our training hotels, and its hotels look clearly more realistic and share no program, room model, corridor style or asset with them (\cref{app:enghotels}).

Two further rendered benchmarks use HM3D houses~\citep{ramakrishnan2021hm3d}: in \twins{}, the camera walks from a room into a copy of it and back, and in \hmnatural{}, into a naturally similar room and back.
\lamarlong{} has 172 clips of 60 or 120\,s cut from real LaMAR~\citep{sarlin2022lamar} recordings with laser-scan ground truth; LaMAR returns are 29 real segments back to an earlier place, 17 with enough overlap to measure ghosting.
Clips of ScanNet++~\citep{yeshwanth2023scannetpp} (validation split), TUM RGB-D~\citep{sturm2012tum}, ETH3D~\citep{schops2019badslam} and 7-Scenes~\citep{shotton2013scene} serve as general scenes.
No clip or house of these benchmarks is used for training, and models read the same 64 keyframes unless noted.

\paragraph{Metrics.}
Two places are \emph{merged} if a method shrinks the distances between the keyframes of one and those of the other to less than half their true length: $q<0.5$, where $q$ is the median ratio of estimated to true distance (\cref{app:metrics}).
A \lamarlong{} clip is \emph{collapsed} if its first and last thirds are merged.
A revisit sees the same place twice, from different positions.
Its \emph{ghosting} $g$ is the median distance between a method's two reconstructions of a surface seen on both visits, and its score is $\max(0, 1-g/50\,\mathrm{cm})$ (revisit AUC).
Keeping places apart is easy if revisits may be displaced, and vice versa, so our main metric, the \emph{joint success rate}, multiplies in each scene unit (a house of \twins{} or a hotel of \hoteltwins{}) the share of clips that keep their look-alike rooms apart by the share of revisits that ghost by at most $\tau$, and averages over units; we report its AUC over $\tau\le50$\,cm.
On general scenes, we report the absolute relative depth error (AbsRel), the absolute trajectory error (ATE) over the path length, the reprojection errors of a method's own depth and poses between neighbouring ($\Cadj$) and revisited keyframes ($\Crev$), and the roughness of surfaces (\cref{app:metrics}).

\paragraph{Baselines.}
Our reference is the frozen \pithree{}.
We run VGGT (on images of $294{\times}392$ pixels), MapAnything and Pi3X~\citep{pi3x2025} without poses, the last two and WorldMirror~\citep{liu2026worldmirror} with our odometry (w/ odometry), and Pi3X with ground-truth poses (w/ GT poses).
The odometry alone is scored with the points of \pithree{}.
We also compare with \pithree{} given every frame and with systems that read all frames: LoGeR~\citep{zhang2026loger}, ABot-Recon~\citep{han2026abotrecon} without and with loop closure, LingBot-Map 2.0~\citep{lingbotmap2_2026} in its released streaming form, which does not re-process keyframes, and DROID-SLAM~\citep{teed2021droid}; \cref{app:joint} adds four more systems and three more models with our odometry.
\ours{} is the mean over three runs on each base model (\cref{tab:jointruns}); ablations are single runs unless marked.

\subsection{Joint success}
\label{sec:main}
As shown in \cref{tab:joint}, \ours{} achieves a higher joint success AUC than all existing models and systems that we tested without ground-truth poses, on all three benchmarks.
These baselines fail in two opposite ways (\cref{fig:sepvsrev,tab:jointparts}).
Without poses, \pithree{} and Pi3X relate sparse keyframes by appearance alone, so they reconstruct most returns in one place but merge look-alike rooms.
ABot-Recon and LoGeR process the video in order and keep most of these rooms apart, but often reconstruct a revisited room as a displaced second copy (\cref{fig:hotelpc,fig:hotelothers}).
DROID-SLAM is the best existing system on \hotelreal{}, where \ours{} is significantly above it (95\% CI of the difference [0.12, 0.57]), but misplaces most returns on \hotelsim{}.

Given the odometry, MapAnything, Depth Anything~3, OmniVGGT and Robust3R follow it and inherit its drift, WorldMirror corrects only small drifts (\cref{app:poseinput}), and Pi3X keeps more rooms apart but ghosts more at revisits than without it.
With our training and the same odometry, MapAnything rises above all of these baselines, as does VGGT, which has no pose input, and Pi3X does best of our four versions, reaching 0.83 instead of 0.11 on \hotelreal{}.
As only the training differs for Pi3X, the gain comes from learning to weigh the two cues.

\subsection{When to trust which cue}
\label{sec:separation}
\paragraph{Where appearance misleads.}
At look-alike places, the odometry is mostly right, and \ours{} follows it: it keeps apart every naturally similar place that \pithree{} merges (\cref{tab:merge}) and all rooms of \hotelreal{}, although the look-alike rooms it sees in training are all rendered.
In 23 of the 188 twin clips, the odometry itself merges the rooms, and so does \ours{}.
More frames are not enough: \pithree{} and VGGT still merge look-alike rooms when they read every frame (\cref{app:systems}). Nor are accurate poses enough for Pi3X: with ground-truth poses, it still merges most twin clips.

\paragraph{Where the odometry misleads.}
At revisits, appearance is right, and \ours{} follows it.
On \hotelsim{}, the odometry misplaces 123 of 150 returns (ghosting above 50\,cm); each of our three runs corrects 118 of them. LaMAR returns show the same (\cref{tab:merge}).

\paragraph{Shifting the injected poses.}
\begin{figure}[t]
\centering
\includegraphics[width=\columnwidth]{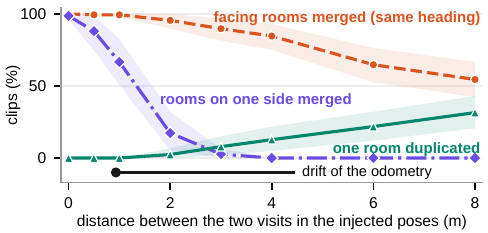}
\caption{\textbf{\ours{} with shifted poses.} Each clip shows two look-alike rooms or one room twice. We inject ground-truth poses but move the second visit to the distance on the horizontal axis. The curves show how often \ours{} then merges the two rooms or duplicates the one room. For facing rooms we also turn the second visit to the heading of the first. The black bar is the drift of our odometry (median to 95th percentile). Shading marks 95\% CIs.}
\label{fig:trust}
\vspace{-7pt}%
\end{figure}
To test the choice directly, we keep the images and inject shifted ground-truth poses (\cref{fig:trust}).
When they place two visits 4\,m apart, \ours{} merges no look-alike rooms on the same side of a corridor, yet joins the two visits to one room in 87\% of the clips.
Heading matters as well: facing rooms mostly stay apart at any distance, but 85\% merge at 4\,m if the injected poses also turn them to the same heading (\cref{app:drift}).

\renewcommand{\dbltopfraction}{0.92}\renewcommand{\topfraction}{0.92}\renewcommand{\textfraction}{0.05}\setcounter{dbltopnumber}{2}%
\subsection{General scenes}
\label{sec:general}
\begin{table}[t]
\caption{\textbf{General scenes} (number of clips). Depth is AbsRel (7-Scenes: registered to its images, \cref{app:metrics}), and ATE is over the path length. Bold marks the better value, unless the ratios per clip (\cref{tab:genratios}) point the other way.}
\label{tab:ordinary}
\centering\footnotesize\setlength{\tabcolsep}{2.2pt}
\begin{tabular}{@{}llccccc@{}}
\toprule
 & & {\scriptsize Depth$\downarrow$} & {\scriptsize ATE$\downarrow$} & {\scriptsize$\Cadj{\downarrow}$} & {\scriptsize$\Crev{\downarrow}$} & {\scriptsize Roughness$\downarrow$} \\
Data & Method & {\scriptsize(\%)} & {\scriptsize(\%)} & {\scriptsize(\%)} & {\scriptsize(\%)} & {\scriptsize($10^{-4}$)} \\
\midrule
ScanNet++ & \pithree{} & 2.81 & 0.36 & 0.69 & 0.78 & 3.14 \\
(67) & \ours{} & \textbf{2.46} & \textbf{0.17} & \textbf{0.65} & \textbf{0.76} & \textbf{3.02} \\
\midrule
TUM RGB-D & \pithree{} & 3.06 & 0.24 & \textbf{0.58} & 0.95 & \textbf{2.61} \\
(30) & \ours{} & \textbf{2.83} & \textbf{0.20} & 0.62 & 0.91 & 2.68 \\
\midrule
ETH3D & \pithree{} & 2.45 & 0.63 & \textbf{0.67} & \textbf{0.86} & \textbf{2.20} \\
(23) & \ours{} & \textbf{2.33} & \textbf{0.48} & 0.78 & 1.04 & 2.25 \\
\midrule
7-Scenes & \pithree{} & 2.35 & 0.64 & 0.42 & \textbf{0.78} & \textbf{2.49} \\
(18) & \ours{} & \textbf{2.09} & 0.64 & \textbf{0.41} & 0.92 & 2.55 \\
\bottomrule
\end{tabular}
\end{table}%
On general scenes, \ours{} should not degrade its base model; it is broadly on par with \pithree{} on the four datasets of \cref{tab:ordinary}. Its depth and trajectories are significantly more accurate on ScanNet++, as are its trajectories on TUM RGB\nobreakdash-D. The reprojection errors change little on ScanNet++ and mostly rise elsewhere (\cref{app:confirm}).
The gain on ScanNet++ remains without our photoreal twins of its training scenes, and mostly without the odometry (\cref{tab:abl}).
\pithree{} collapses many of the real \lamarlong{} clips, and \ours{} none in any run (\cref{tab:merge,fig:lamarpc}; longer ones in \cref{app:long}).

\subsection{Ablations}
\label{sec:ablation}
\begin{table*}[t]
\caption{\textbf{Ablations.} Merged counts \twins{} clips (of 188), collapsed \lamarlong{} clips (of 172). Roughness pools ScanNet++ and TUM RGB-D. Rows marked $^\dagger$ are means of three runs. Bold and underline mark the best two above the last group.}
\label{tab:abl}
\centering\footnotesize\setlength{\tabcolsep}{2.8pt}
\begin{tabular}{@{}lcccccccccc@{}}
\toprule
 & \multicolumn{3}{c}{\scriptsize Joint success AUC$\uparrow$} & {\scriptsize\twins{}} & {\scriptsize\lamarlong{}} & {\scriptsize Roughness$\downarrow$} & \multicolumn{4}{c}{\scriptsize ScanNet++ (\%)} \\
\cmidrule(lr){2-4}\cmidrule(lr){8-11}
Variant & {\scriptsize\twins{}} & {\scriptsize\shortstack{\hoteltwins{}-\\Sim}} & {\scriptsize\shortstack{\hoteltwins{}-\\Real}} & {\scriptsize Merged$\downarrow$} & {\scriptsize Collapsed$\downarrow$} & {\scriptsize($10^{-4}$)} & {\scriptsize Depth$\downarrow$} & {\scriptsize ATE$\downarrow$} & {\scriptsize$\Cadj{\downarrow}$} & {\scriptsize$\Crev{\downarrow}$} \\
\midrule
\pithree{} & 0.00 & 0.14 & 0.03 & 187 & 39 & 3.04 & 2.81 & 0.36 & 0.69 & 0.78 \\
\ours{}\smash{$^\dagger$} & \textbf{0.72} & \underline{0.87} & \textbf{0.79} & \underline{27.7} & \textbf{0} & 2.97 & 2.46 & 0.17 & \underline{0.65} & 0.76 \\
\midrule
w/o odometry\smash{$^\dagger$} & 0.00 & 0.15 & 0.05 & 188.0 & 40.7 & 2.97 & 2.50 & 0.19 & 0.75 & 0.81 \\
\multicolumn{11}{@{}l}{\textit{Training data}} \\
w/o in-clip twin pairs\smash{$^\dagger$} & 0.34 & 0.68 & 0.63 & 116.0 & 1.3 & 2.95 & 2.42 & \textbf{0.15} & 0.66 & 0.75 \\
\quad w/o copied rooms & 0.50 & \textbf{0.88} & \textbf{0.79} & 76 & \textbf{0} & \underline{2.93} & 2.46 & \underline{0.16} & 0.66 & \underline{0.73} \\
\quad w/o photoreal twins & 0.55 & \underline{0.87} & 0.75 & 60 & \textbf{0} & \underline{2.93} & \underline{2.41} & \underline{0.16} & \underline{0.65} & 0.80 \\
w/o training hotels & 0.68 & 0.71 & \textbf{0.79} & 34 & \textbf{0} & 2.96 & \underline{2.41} & \underline{0.16} & 0.70 & 0.85 \\
w/o revisits & 0.59 & 0.80 & 0.67 & 52 & \textbf{0} & 2.99 & 2.50 & \underline{0.16} & 0.68 & 0.80 \\
w/o drift in training\smash{$^\dagger$} & \underline{0.69} & 0.78 & 0.43 & \textbf{23.3} & \textbf{0} & 3.05 & 2.51 & 0.20 & 0.76 & 1.09 \\
w/o real depth\smash{$^\dagger$} & 0.65 & 0.86 & 0.77 & 42.3 & \textbf{0} & 3.02 & 2.59 & 0.17 & 0.75 & 0.89 \\
\multicolumn{11}{@{}l}{\textit{Training-only point branch}} \\
w/o point losses\smash{$^\dagger$} & \underline{0.69} & \underline{0.87} & \underline{0.78} & 33.0 & \textbf{0} & 3.05 & 2.69 & 0.18 & 0.69 & 0.77 \\
Point losses via frozen branch\smash{$^\dagger$} & 0.58 & \textbf{0.88} & \textbf{0.79} & 57.7 & \underline{0.7} & \textbf{2.92} & \textbf{2.39} & 0.17 & \textbf{0.61} & \textbf{0.66} \\
\multicolumn{11}{@{}l}{\textit{Pose input at test time (same trained model)}} \\
ABot-Recon poses\smash{$^\dagger$} & 0.83 & 0.91 & 0.82 & 5.3 & 0 & 2.97 & 2.46 & 0.17 & 0.67 & 0.76 \\
Denser odometry ($\Delta{=}4$)\smash{$^\dagger$} & 0.84 & 0.91 & 0.80 & 6.7 & 0 & 2.97 & 2.46 & 0.17 & 0.66 & 0.76 \\
Ground-truth poses\smash{$^\dagger$} & 0.85 & 0.92 & 0.82 & 5.3 & 0 & 2.97 & 2.46 & 0.16 & 0.66 & 0.76 \\
\bottomrule
\end{tabular}
\end{table*}%
\Cref{tab:abl} changes one component at a time (definitions in \cref{app:variants}).
\emph{Odometry.} Without it, the blocks merge twin rooms and collapse long walks about as often as \pithree{}, so the separation comes from the odometry.
\emph{Training data.} Without in-clip twin pairs, \ours{} merges 116.0 instead of 27.7 twin clips although it reads the same odometry.
Removing any one source of twin pairs lowers joint success mainly on one rendered benchmark; without the training hotels, it stays at 0.79 on \hotelreal{} (\cref{app:ablpaired}).
Without revisits in training, more rooms merge and revisits ghost more, so joint success falls significantly on all three benchmarks.
Training without odometry drift keeps as many rooms apart, but revisits ghost more, which lowers joint success on both \hoteltwins{} benchmarks.
Twin pairs thus teach the blocks to separate places, drift teaches them to correct the odometry precisely by appearance, and revisits in training help with both.
Without real LiDAR depth, more twin clips are merged, and depth on ScanNet++ becomes less accurate.
\emph{Training-only point branch.} Without the point losses, most of the depth gain on ScanNet++ disappears.
Passing them through the frozen point branch instead of a trained copy keeps this gain but merges significantly more twin clips.
\emph{Pose input.} A better odometry helps without retraining: ABot-Recon, whose poses alone displace revisited rooms (\cref{tab:jointparts}), a denser odometry, which is slower than real time, and ground-truth poses all prevent most twin merges.
\pithree{} itself computes our odometry, so the information that separates look-alike places comes from the order and density of the video, not from a second network.
Odometry from the other base models often lowers joint success (\cref{app:sources}).

\paragraph{Cost.}
\label{sec:cost}
On one RTX 4090, the odometry of a 10\,fps video runs in real time during the recording; for a video recorded earlier, it takes 0.86\,s per second of video.
Afterwards, \ours{} takes 1.91\,s for 64 keyframes, compared with 1.63\,s for \pithree{} (\cref{app:cost}).
\section{Limitations}
\label{sec:limits}
Where the odometry itself merges two look-alike places, both cues agree, and \ours{} merges them too.
If it misjudges a turn by more than 90$^\circ$ at a return, \ours{} mostly duplicates the revisited room (\cref{app:drift}).
Outdoor look-alike places, such as repeated facades, are untested; with a frozen base model, we expect them to need mainly new clips.

\section{Conclusion}
\label{sec:conclusion}
Feed-forward models merge look-alike places, and streaming methods often duplicate revisited ones.
\ours{} gives a frozen feed-forward model a visual odometry through pose-injection blocks.
On three benchmarks with look-alike rooms, it has higher joint success than all existing methods we tested without ground-truth poses.
\ours{} collapses none of 172 clips of real long walks and stays broadly on par with \pithree{} on four general datasets; the same training works on three other base models.
This suggests that feed-forward models can learn when to trust a drifting odometry and when appearance, if trained where the two disagree.
\FloatBarrier%
\section*{Impact Statement}
This paper presents work whose goal is to advance the field of machine learning, with applications such as robots and augmented reality devices that map buildings from video.
There are many potential societal consequences of our work, none of which we feel must be specifically highlighted here.
Our real hotel videos were recorded by the authors, and will be released, with the permission of the hotels.

\section*{AI Disclosure Statement}
We used generative AI tools to assist with implementing and debugging experimental code, analysing results, drafting and editing the text, and searching the related literature.
The authors directed the research, reviewed all AI-assisted outputs (code was tested, numbers were checked against the experiment logs, and references against the original papers), and take full responsibility for the content.
AI agents also built the hotels of our training data (\cref{app:data}) and the hotels of \hotelsim{} (\cref{app:enghotels}).%

\newpage
\appendix
\crefalias{section}{appendix}
\crefalias{subsection}{appendix}
\crefalias{subsubsection}{appendix}
\onecolumn
\makeatletter\setlength{\@fptop}{0pt}\makeatother%
\section*{Appendix}
\begin{itemize}
\setlength{\itemsep}{1pt}\setlength{\parskip}{0pt}
\item \Cref{app:impl,app:data}: implementation details, inference cost and training data.
\item \Cref{app:protocol,app:evaluation}: benchmarks, metrics and settings of the baselines.
\item \Cref{app:joint} (\cref{sec:main}): joint success of all methods, and existing models given every frame or poses.
\item \Cref{app:drift} (\cref{sec:separation}): response to shifted injected poses.
\item \Cref{app:basemodels,app:confirm} (\cref{sec:general}): long walks and general scenes, on all four base models.
\item \Cref{app:ablations} (\cref{sec:ablation}): definitions and significance of the ablations, and other pose sources.
\item \Cref{app:qual}: further reconstructions, including two misplaced rooms.
\end{itemize}

\section{Implementation Details}
\label{app:impl}
\subsection{Model and Odometry}
\paragraph{Input.}
\pithree{} encodes each frame with a DINOv2 ViT-L/14 encoder~\citep{oquab2024dinov2} and adds five register tokens~\citep{darcet2024registers} before its decoder blocks.
Keyframes are resized to 294$\times$392 pixels (height $\times$ width); portrait frames are read with the transposed grid, and frames of other aspect ratios are first centre-cropped to 4:3.

\paragraph{Odometry.}
The odometry runs the frozen \pithree{} in bfloat16 on windows of $L=24$ consecutive frames of the 10\,fps stream at 392$\times$518 pixels with a stride of $\Delta=12$; the last window is aligned to the end of the clip.
Each new window is attached to the trajectory through the frames that they share.
Its rotation is the chordal mean of the rotation offsets over these frames.
Its scale is the median over these frames of the median ratio of the two depth predictions, on pixels with positive depth that are among the 70\% most confident ones of the frame in both windows.
Its translation is the mean offset of the shared camera centres.
The trajectory keeps the frame and scale of the first window, and its poses are interpolated at the keyframes.

\paragraph{Injection blocks.}
The blocks follow the pose-injection blocks of Pi3X~\citep{pi3x2025}: width 1024, 16 heads, an MLP ratio of 4, and normalized queries and keys.
They are inserted after decoder blocks 1, 9, 17, 25 and 33 of \pithree{} (counted from 0), which are global-attention blocks, and attend across the patch tokens $x$ of all keyframes; each adds $\gamma_1 W_o\,\mathrm{Attn}(\mathrm{LN}_1 x) + \gamma_2\,\mathrm{MLP}(\mathrm{LN}_2 x)$ to them, with LayerScale factors $\gamma_1$ and $\gamma_2$.
All heads use geometric transform attention~\citep{miyato2024gta}.
Let $\bar{\mathbf{T}}_i$ be the odometry pose $\Tvo_i$ expressed relative to the first keyframe, with its translation divided by the mean distance of the other keyframes to the first one (we skip this division if no translation exceeds 0.02 in the units of the odometry), and let $P_i=\bar{\mathbf{T}}_i^{-1}\in\mathrm{SE}(3)$.
In each head of dimension $d=64$, the first 32 channels form 8 groups of 4 to which $\rho(M)$ applies the $4{\times}4$ matrix $M$; the next 16 and the last 16 channels carry a rotary encoding of the horizontal and the vertical patch position (base 100), which acts on $q$, $k$ and $v$ and is inverted on the output.
For a query token of keyframe $i$, with key and value tokens $j$ over the patch tokens of all keyframes, where $P_j$ belongs to the keyframe of token $j$, and with $q,k,v$ the per-head projections of $\mathrm{LN}_1 x$, each head computes
\begin{equation}
o_i = \rho(P_i)\textstyle\sum_j \mathrm{softmax}_j(\ell_{ij})\,\rho(P_j^{-1})\, v_j,\qquad
\ell_{ij} = d^{-1/2}\,\big(\rho(P_i^{\top}) q_i\big)^{\top}\rho(P_j^{-1})\,k_j .
\label{eq:gta}
\end{equation}
The logits depend on the odometry only through the relative pose $P_iP_j^{-1}$.
The output projection $W_o$ and the last MLP layer of each block are initialized to zero, the LayerScale factors to 0.01, and the other weights to the PyTorch defaults.

\subsection{Training}
\label{app:training}
\begin{table}[!htb]
\caption{\textbf{Training configuration of \ours{}}.}
\label{tab:hyper}
\centering\small\setlength{\tabcolsep}{4pt}
\resizebox{\textwidth}{!}{%
\begin{tabular}{@{}ll@{}}
\toprule
Item & Value \\
\midrule
Steps; warm-up; schedule & 5{,}000; 150; cosine to 0.1 of the base rate \\
GPUs; clips per GPU and step & 6; one clip of $S$ keyframes, $S$ drawn from \{8, 16, 24, \ldots, 64\} \\
Real steps (ARKitScenes, LiDAR) & every 4th step \\
Optimizer; weight decay & AdamW; 0.01 \\
Learning rate: blocks; point-branch copy & $10^{-3}$; $5\times10^{-5}$ \\
Gradient clipping (per group) & norm 1.0 \\
Input blending of the copy (frozen $\to$ fused tokens) & over the first 1{,}500 steps \\
Loss weights: depth $\lambda_d$, anchor $\lambda_a$, consistency $\lambda_c$, points $\lambda_x$ & 1.0, 0.3, 1.0, 1.0 \\
Pair weights: different rooms, different visits & 2, 2 (other pairs 1) \\
Real steps: weight of depth and point losses; depth cut-off & 0.5; 5\,m \\
Odometry corruption: share left uncorrupted & 0.1 \\
\quad scale / rotation random walk (per $\sqrt{\mathrm{m}}$) & $\sigma\sim U[0,0.02]$ in log scale; $\sigma\sim U[0,0.3]^\circ$ \\
\quad tracking breaks: probability, count, rotation, translation & 0.2; 1 or 2; $U[5,25]^\circ$; $U[0,0.5]$\,m \\
\quad scale jumps: probability, factor & 0.1; $U[0.7,1.4]$ \\
Precision & bfloat16 autocast, fp32 heads and parameters \\
\bottomrule
\end{tabular}}
\end{table}
\paragraph{Runs.}
\Cref{tab:hyper} lists the configuration.
A run takes about 10\,h on six Mars X203 GPUs with 64\,GB each.
The three runs differ only in the seed, which determines the data order and the corruption of each sample, and we use the last step of each.

\paragraph{Losses.}
In $\Lpose$, $\epsilon^2$ is $10^{-4}$, and the doubled weights apply only to pairs whose two keyframes both lie in rooms.
The scales are $\kappa=\exp\operatorname{median}(\log z^{\ast}-\log\tilde z)$ and $\mu=\operatorname{median}(\log z^{\ast}-\log z)$ over pixels with true depth between 0.05 and 20\,m, for $\kappa$ on a $2{\times}$ subsampled grid.
The same pixels are the valid pixels of $\Ldepth$ and $\mathcal{L}_{\mathrm{xyz}}$; $\Lanchor$ uses all pixels.

In $\Lcons$, the pixels $p$ are the 70\% most confident ones of the frozen \pithree{} on a $2{\times}$ subsampled grid, projected with the pinhole intrinsics implied by the local points of \pithree{}.
Occluded pixels ($y_z>1.1\,z_b$) and pixels at depth discontinuities (the four depths of the frozen \pithree{} around $\mathbf{u}$ differ by more than 5\%) are excluded, and $h(e)=e^2/(2\delta)$ for $|e|\le\delta$ and $|e|-\delta/2$ otherwise, which is the Huber loss~\citep{huber1964} divided by its threshold $\delta=0.05$.
Neighbouring keyframes are one or two apart.
Revisit pairs, at most 32 per step, are selected with the ground truth: they share at least 30\% of their view and lie at least 8 keyframes and 3\,m of path apart.
$\Lcons$ averages over the valid pixels of each direction of a pair and then over the directions with at least 200 of them.

\paragraph{Real clips.}
Real steps use ARKit poses with equal weights for all pairs and a least-squares scale in place of $\kappa$.
Their depth and point losses use LiDAR depth up to 5\,m at half weight, and their odometry is not corrupted.

\paragraph{Training-only point branch.}
The copy of the point decoder and point head of \pithree{} has 66.7M parameters.
Over the first steps, its input is blended from the tokens of the frozen \pithree{} to the fused tokens (\cref{tab:hyper}). The gradients of the depth, point and anchor losses reach the blocks through it.

\paragraph{Keyframes and odometry of the training clips.}
Training clips are stored with every 10\,fps frame and the odometry computed on these frames.
For the photoreal twins, it is computed per room segment and joined across each cut by the ground-truth relative pose, with noise that grows with the distance between the two cameras; later segments take the scale of the first up to a small random factor.
For half of the samples, the $S$ keyframes are spaced uniformly with random jitter, first and last frame fixed; for the other half, they are the first and last frame and $S{-}2$ distinct random frames.

On rendered steps, the odometry of most samples is also corrupted, with the parameters of \cref{tab:hyper}.
\emph{Drift} is a random walk along the path in log scale and in rotation, mostly about the vertical axis.
\emph{Tracking breaks} move all keyframes after one or two random cuts by a random translation and a random rotation about a nearly vertical axis.
\emph{Scale jumps} rescale all positions after a random cut.
Every corrupted sample drifts; breaks and jumps are drawn independently.
The rotations of breaks and the scale jumps are applied about the last position before the cut, the rotation of the drift about the two horizontal axes has a third of the $\sigma$ in \cref{tab:hyper}, and metres are converted to the units of the odometry with an assumed walking speed of 0.7\,m/s.

\subsection{Other Base Models}
\label{app:others}
\oursOn{Pi3X} trains the five pose-injection blocks of Pi3X, starting from the weights of Pi3X, with our data, corrupted odometry and losses for 5{,}000 steps at a learning rate of $5\times10^{-5}$; the rest of Pi3X stays frozen, and the depth and point losses pass through its frozen point branch.
\oursOn{VGGT} inserts five of our blocks after global-attention layers 0, 6, 11, 16 and 22 of the frozen VGGT~\citep{wang2025vggt} at $294{\times}392$, trains them like \ours{} with a training-only copy of the depth head of VGGT, and decodes with the frozen camera and depth heads of VGGT.
\oursOn{MapAnything} inserts five blocks of the width of MapAnything~\citep{keetha2025mapanything} after blocks 0, 4, 6, 8 and 12 of its multi-view transformer at $392{\times}518$, trains them in the same way with a training-only copy of its dense head, and reads the camera intrinsics but not the pose input of MapAnything.
Where the losses refer to the frozen \pithree{}, these versions use their own frozen base model instead; for Pi3X, it reads the same odometry.

\subsection{Inference Cost}
\label{app:cost}
We measure on one RTX 4090 with the keyframes already on the GPU, as the median of 20 passes; memory is the peak, weights included.
For 64 keyframes, \pithree{} takes 1.63\,s and 5.05\,GB and \ours{} 1.91\,s and 5.33\,GB; for 128 keyframes, \pithree{} takes 4.52\,s and 6.52\,GB and \ours{} 5.42\,s and 6.72\,GB.
Before that, during the recording, the odometry processes 11.62 frames per second in 4.55\,GB.
The denser odometry of \cref{sec:ablation} ($\Delta=4$) processes 3.78 frames per second, less than the 10 that the video delivers.

\section{Training Data}
\label{app:data}
\begin{table}[!htb]
\caption{\textbf{Training data.} Share is the expected fraction of the training steps. Clips that contain a look-alike pair make up 0.235 of them.}
\label{tab:data}
\centering\footnotesize\setlength{\tabcolsep}{8pt}
\begin{tabular}{@{}llrr@{}}
\toprule
Clips & Source & Number & Share \\
\midrule
Real clips with LiDAR depth & ARKitScenes & 178 & 0.250 \\
General walks & HM3D & 1{,}394 & 0.402 \\
\midrule
Copied rooms, identical & HM3D & 36 & 0.030 \\
Copied rooms, dimmed & HM3D & 36 & 0.015 \\
Copied rooms, one more object & HM3D, HSSD & 28 & 0.015 \\
Control rooms (B differs from A) & HM3D & 24 & 0.015 \\
Returns to the first room & HM3D & 66 & 0.075 \\
\midrule
Photoreal twins & ScanNet++ training scenes & 1{,}110 & 0.113 \\
\midrule
Hotel floors, twins & Blender & 196 & 0.063 \\
Hotel floors, returns & Blender & 89 & 0.014 \\
Hotel floors, controls & Blender & 52 & 0.008 \\
\bottomrule
\end{tabular}
\end{table}%

\paragraph{Copied rooms, control rooms and returns.}
These clips (\cref{tab:data}) come from 18 worlds built from 6 HM3D training houses~\citep{ramakrishnan2021hm3d} as shown in \cref{fig:data}: we cut a floor across a straight corridor and join the part that contains a room A with a copy of itself, rotated by 180$^\circ$ about the vertical axis through the centre of the corridor.
The copy B of room A lies 6.5--21.5\,m from A.
It is identical to A, dimmed gradually to 55\% of its brightness over its far 45\%, or given one more object from HSSD~\citep{khanna2024hssd}: a chair, a chest of drawers or a potted plant.
Twin clips walk through A, along the corridor through B and back to A.
Control clips walk from A to the copy of a different room of the floor and back.
Return clips walk from A toward B and turn back partway along the corridor or after looking at B from its doorway.
All are rendered with flat lighting along walking paths that pause to look around in each room; camera rotations come from ARKitScenes training recordings or from synthesized head motion, and camera effects are simulated.

\paragraph{Photoreal twins.}
These clips come from 74 scenes of the official ScanNet++ training split~\citep{yeshwanth2023scannetpp}.
For each scene, we fit 3D Gaussian splats~\citep{kerbl2023gaussians} to its DSLR images and render them along the real iPhone trajectory of the scene, resampled to walking pace.
The second room of a clip is rendered from the same splats, placed as if across a corridor.
It is unchanged, mirrored, relit over part of the room, stripped of one piece of furniture, or given a moved copy of one, each in a fifth of the clips.
A clip visits the first room, the second room and, in 60\% of the clips, the first room again, with no frames between the rooms.

\begin{figure*}[!htb]
\centering
\includegraphics[width=\textwidth]{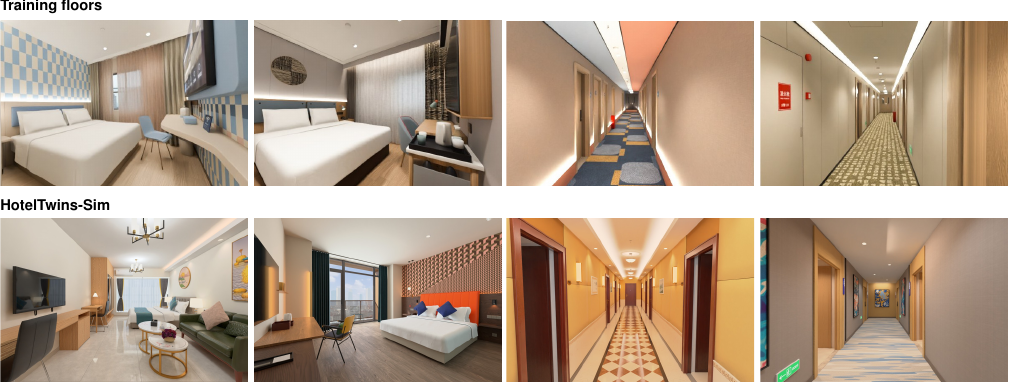}
\caption{\textbf{Rendered hotels.} Rooms and corridors of our training floors (top) and of \hotelsim{} (bottom), which we use only for evaluation.}
\label{fig:hotelrenders}
\end{figure*}

\paragraph{Hotel floors.}
These floors are built by Blender programs that Claude Opus 5.5, an AI agent, wrote (\cref{fig:hotelrenders}, top).
From a random seed, a program builds a floor with a straight corridor of 26--36\,m, two or three instances of one room model with identical furniture, and one room of a different design.
One instance lies across the corridor from the first and, on most floors, another on the same side; some instances are mirrored.
Room models are generated from random parameters or modelled after one photographed hotel room, and corridor styles after corridor photos.
The photos are publicly available online and serve only as visual references; none is used as a texture.
Materials, models and sky maps are CC0 assets from ambientCG~\citep{ambientcg} and Poly Haven~\citep{polyhaven}.
The frames are path-traced with Cycles along walking paths that imitate a hand-held camera, with automatic exposure and simulated camera effects.
Twin clips visit two or three instances of the room model, return clips walk a few metres along the corridor and back to the first room, and control clips go to the room of a different design and back.
Return clips whose own odometry is off by more than 30$^\circ$ at the return are not used.

\paragraph{General walks and real clips.}
General walks are walks and look-around paths through single rooms or whole floors of 526 HM3D training houses, without twins.
Real clips are ARKitScenes~\citep{baruch2021arkitscenes} recordings rotated upright, with ARKit poses and LiDAR depth.

\paragraph{Held out from training.}
No evaluation recording, clip or house is used for training.
The HM3D houses of all evaluation sets are disjoint from those of our training data, and the ScanNet++ training scenes from the validation scenes.
We exclude the training floors whose corridor was modelled after a hotel that is also in \hotelreal{}.
The programs of \hotelsim{} were written independently of those of the training floors, and the two share no room model, corridor style or asset.
\pithree{} itself was trained on data that includes ScanNet++ and ARKitScenes~\citep{wang2025pi3}.

\paragraph{Licences.}
We use all data for non-commercial research only.
HM3D is provided under the \href{https://matterport.com/legal/matterport-end-user-license-agreement-academic-use-model-data}{Matterport End User License Agreement for Academic Use of Model Data}, ScanNet++ under the ScanNet++ Terms of Use, ARKitScenes under Apple's licence for the dataset, and HSSD under CC~BY-NC~4.0.
Of the data used only for evaluation, LaMAR is released under CC~BY-SA~4.0, TUM RGB-D under CC~BY~4.0, ETH3D under CC~BY-NC-SA~4.0, and 7-Scenes under a Microsoft Research licence for non-commercial use.

\section{Benchmarks}
\label{app:protocol}
\subsection{Overview}
\label{app:protocolsub}
\begin{table}[!htb]
\caption{\textbf{Benchmarks}, all held out from training (\cref{app:data}). Unless noted, ground-truth poses come from the renderer or the dataset. The ground-truth depth is the iPhone LiDAR depth on ScanNet++ and the sensor depth on TUM RGB-D, ETH3D and 7-Scenes.}
\label{tab:bench}
\centering\footnotesize\setlength{\tabcolsep}{4.5pt}
\begin{tabular}{@{}llll@{}}
\toprule
Benchmark & Data & Size & Tests \\
\midrule
\hotelreal{} & real RGB-D; reference by RGB-D SLAM & 6 hotels; 40 clips, 6 walks & look-alike rooms, revisits \\
\hotelsim{} & rendered in Blender & 50 hotels; 350 clips & look-alike rooms, revisits \\
\twins{} & rendered from HM3D & 29 houses; 188 clips & look-alike rooms, revisits \\
\midrule
\hmnatural{} & rendered from HM3D & 34 houses; 54 clips & naturally similar rooms \\
\lamarlong{} & real iPhone; laser-scan poses & 172 clips & collapse of long walks \\
LaMAR returns & real iPhone; laser-scan poses & 29 segments; 17 for ghosting & revisits \\
\midrule
ScanNet++ & real iPhone & 49 scenes; 67 clips & general scenes \\
TUM RGB-D & real RGB-D & 30 clips & general scenes \\
ETH3D & real RGB-D & 23 clips & general scenes \\
7-Scenes & real RGB-D & 18 clips & general scenes \\
\bottomrule
\end{tabular}
\end{table}
Videos of all benchmarks (\cref{tab:bench}) are read at 10\,fps (the frame nearest to each multiple of 0.1\,s); the odometry runs on all these frames, and models read 64 keyframes, unless noted, spaced uniformly in time (on LaMAR, the ground-truth frames nearest to them). On LaMAR, the odometry runs over each continuous recording segment and is then cut into clips.
The worlds of \twins{} are built like the copied-room worlds of our training data, from other houses.
The two rooms of an \hmnatural{} clip have the same type and lie on the same floor.

\lamarlong{} consists of clips of 60 or 120\,s, starting every 30\,s, from the iPhone recordings of LaMAR~\citep{sarlin2022lamar} at its three locations CAB (47 clips), HGE (100) and LIN (25).
A clip is kept if it stays on one floor (height range below 1.5\,m), has a true path of at least 25\,m and at least 64 ground-truth frames, and does not return: the centroids of its first and last thirds are at least 8\,m apart, and no frame of the first third lies within 2\,m of a frame of the last.
LaMAR returns are recording segments that return to an earlier place; ghosting is computed on the 17 whose two visits share enough visible surface.

\subsection{\hotelreal{}}
\label{app:hotels}
\begin{figure*}[!htb]
\centering
\includegraphics[width=0.9\textwidth]{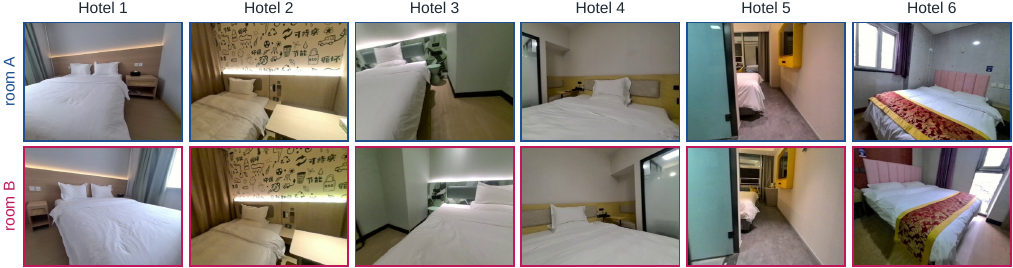}
\caption{\textbf{Rooms A and B of the six real hotels}, from similar viewpoints. In hotels 1, 3, 4 and 6, the two rooms mirror each other.}
\label{fig:hotelrooms}
\end{figure*}

\paragraph{Recordings.}
We recorded pairs of rooms of the same type in 6 hotels with the permission of the hotels (\cref{fig:hotelrooms}).
Apart from mirroring, the two rooms look almost the same in hotels 1 to 3; in hotel 4, only the pattern of the curtains differs, and in hotels 5 and 6, the window side has a different layout.
\pithree{} still merges the rooms in all 9 clips of hotels 5 and 6.
The hotels are not named. People are visible in about 3\% of the frames; none is recognizable in our figures, and we will anonymize them before the release.
The camera is a hand-held SIC-MR-30, which records colour (1280$\times$960) and time-of-flight depth at about 15\,fps; the frames are resampled to 10\,fps, centre-cropped to the aspect ratio of our input and resized, and the intrinsics are recovered from the point clouds of the camera.

Each room has two printed AprilTags~\citep{olson2011apriltag} of side 0.16\,m, one on the far wall and one by the door, which mark the room visits and give metric scale.
Both rooms use the same two tags, so the tags do not tell the rooms apart.
Nor do they cause the merges: with the tags painted over in all input images, \pithree{} still merges the rooms in 37 of the 40 clips and \ours{} in none, and the joint success AUC falls from 0.79 to 0.77 for \ours{} and from 0.47 to 0.32 for DROID-SLAM.

\paragraph{Clips.}
We name a route by the rooms it visits in order, so that an A--B--A walk goes from room A to room B and back to A.
The 40 two-room clips come from 13 recordings: 12 are whole recordings, and 28 are cut from recordings that visit a room again (A--B--A--B, A--B--A and B--A--B).
They last 68 to 198\,s, and the two rooms lie 3.7 to 14.6\,m apart.
Of these clips, 15 return to a room after visiting the other, with 19 returns in all.
The 6 single-room walks, which go down the corridor and back into the room, add 6 returns.
Of the 25 returns, 17 are distinct, as cut clips repeat returns of the whole recordings.
Clips of hotel 6 that cross a sensor dropout (25 empty frames) are excluded.

\paragraph{Reference.}
Merges, placement (defined in \cref{app:metrics}) and ATE use the poses of a reference as ground truth: DROID-SLAM~\citep{teed2021droid} run on colour and sensor depth at half resolution.
Joint success uses it only to decide which rooms are merged, as ghosting is measured with feature matches and tags.
The DROID-SLAM row of \cref{tab:joint} is the same system reading only colour, so its ATE may be favoured by this choice; it also has the lowest ATE on \twins{}, however, where the ground truth is exact.
Sensor depth fixes the scale of the reference. On the 19 returns of the two-room clips, the reference closes to 3.1\,cm in the median and 10.4\,cm at most.

We check that a reference keeps tracking, closes its own revisits within 10\,cm, agrees with tape measurements, keeps the two rooms apart, and agrees across recordings of the same rooms.
Four recordings narrowly miss one of these checks; we keep them.
Apart from these, on three single-room walks, the reference does not close its own revisit (by 1.9 to 9.8\,m); their ghosting is scored as on all other clips.
As the rows with ground-truth poses in \cref{tab:joint,tab:abl} read the reference, we also score them without these three walks: their AUC is then 0.59 instead of 0.48 for Pi3X and 0.84 instead of 0.82 for \ours{}.

\paragraph{Ghosting on \hotelreal{}.}
On returns to the same room, we match SIFT features~\citep{lowe2004sift} between keyframes of the two visits.
We keep mutual nearest neighbours that pass a ratio test of 0.8 and an essential-matrix check with MAGSAC++~\citep{barath2020magsacpp} (threshold 1\,px), and frame pairs with at least 25 inliers and an inlier ratio of 0.3; all methods use the same matches.
Every inlier is lifted with the method's own point maps of the two frames, and we take the median distance per frame pair (at least 20 valid points) and the median over pairs.
The scale is the known side length of the tags divided by the median side length of the tags lifted with the method's own points.
About 18\% of the matches lie on the tags. If the tags and a margin of 8\,cm around them are masked before matching, the joint success AUC changes from 0.79 to 0.78 for \ours{}, from 0.03 to 0.04 for \pithree{} and from 0.47 to 0.45 for DROID-SLAM.

\subsection{\hotelsim{}}
\label{app:enghotels}
Claude Opus 5.6, an AI agent, built each hotel as one floor in Blender (\cref{fig:hotelrenders}, bottom).
As for the training floors, publicly available online photos served only as visual references, and all assets are CC0.
A floor contains three copies A, B and C of one room and a fourth room D of another style.
B lies across the corridor from A and C on the same side as A, and B, C or both may be mirrored left to right.

The 50 hotels have 350 clips, seven per hotel, rendered along paths that imitate a hand-held camera.
Four routes visit look-alike rooms (A--B--C, A--C, A--B--A, A--C--A) and test separation and placement.
Three return to the same room and test revisits: they walk down the corridor and back, turn halfway along the corridor, or visit D in between (A--D--A).
The return to A in the other routes, past a look-alike room, is not scored as a revisit in the tables. With these 100 returns included, the joint success AUC of \ours{} stays at 0.87, and that of Pi3X with odometry falls from 0.50 to 0.40.

\section{Metrics and Baseline Settings}
\label{app:evaluation}
\subsection{Metrics}
\label{app:metrics}
\paragraph{Merged places.}
Let $\mathbf{t}_i$ be the estimated and $\mathbf{t}^{\ast}_i$ the true camera position of keyframe $i$.
For a set $\mathcal{P}$ of keyframe pairs whose true distance is at least 3\,m, we compute the median ratio of estimated to true distance,
\begin{equation}
q(\mathcal{P})=\operatorname*{median}_{(i,j)\in\mathcal{P}}\;\frac{s\,\lVert\mathbf{t}_i-\mathbf{t}_j\rVert}{\lVert\mathbf{t}^{\ast}_i-\mathbf{t}^{\ast}_j\rVert},
\label{eq:q}
\end{equation}
where the scale $s$ is the median ratio of true to estimated distance over keyframe pairs at most four keyframes apart with a true distance of at least 0.2\,m (all pairs if fewer than 10).
For each visit to the place that the camera enters first, $\mathcal{P}$ holds the pairs of one keyframe from this visit and one from the other place, and the two places are \emph{merged} on this visit if $q<0.5$.
A clip is merged if any two of its places are merged on any visit; non-finite poses count as merged.
The places are the two rooms of a clip in \twins{}, \hmnatural{} and \hotelreal{}, every two copies of a room on a route in \hotelsim{}, and the first and last thirds of a clip in \lamarlong{}, where a merged clip is called \emph{collapsed}.
\label{app:threshold}%
The comparison does not depend on the threshold of 0.5: on \twins{}, the counts of \pithree{} and \ours{} hardly change between 0.4 and 0.8, and on \lamarlong{}, \pithree{} collapses 30 clips at a threshold of 0.4 and 50 at 0.6, and no run of \ours{} collapses more than 1.

\paragraph{Ghosting.}
Let pixel $p$ of a keyframe of the second visit and pixel $p'$ of a keyframe of the first visit show the same surface point.
The method lifts both to 3D points $\mathbf{y}(p)$ and $\mathbf{y}(p')$ with its own poses and its own points, and
\begin{equation}
g=\operatorname*{median}_{p}\;\operatorname*{median}_{p'}\;\lVert \mathbf{y}(p)-\mathbf{y}(p')\rVert
\label{eq:ghost}
\end{equation}
is the ghosting of the revisit, where the inner median is over all keyframes of the first visit that show the point of $p$ (on \hotelreal{}, the medians are taken per frame pair and then over the pairs), after the poses and points are scaled to the ground truth by the scale of the similarity transform that aligns all estimated camera centres with the true ones, or on \hotelreal{} by the size of the AprilTags (\cref{app:hotels}).
We report the median over revisits.

The correspondences $(p,p')$ come from the ground-truth depth and poses on rendered clips (visible and depth-consistent pixels only), from the iPhone depth on LaMAR returns (high confidence, up to 5\,m, tolerance $\max(1\,\mathrm{cm}, 1\%\,z)$), and from feature matches on \hotelreal{} (\cref{app:hotels}).
We use pixels where \pithree{} is confident and the method has a valid point; a clip with fewer than 200 of them has infinite ghosting.
The odometry and ORB-SLAM3 give only poses, so they are scored with the points of \pithree{}, rescaled by the ratio of the median distances between consecutive keyframes.

\paragraph{Joint success.}
A \emph{unit} $u$ contains both kinds of test: look-alike rooms and revisits.
With $a_u$ the share of its clips with look-alike rooms that are not merged and $R_u$ its revisits, the joint success rate at tolerance $\tau$ is
\begin{equation}
J(\tau)=\frac{1}{|U|}\sum_{u\in U} a_u\,\frac{1}{|R_u|}\sum_{r\in R_u}\mathbf{1}\big[\,g_r\le\tau\,\big],
\qquad
\mathrm{AUC}=\frac{1}{50\,\mathrm{cm}}\int_0^{50\,\mathrm{cm}}\! J(\tau)\,d\tau .
\label{eq:joint}
\end{equation}
Missing or failed runs count as merged and as infinite ghosting.
The units are the 29 houses of \twins{}, whose revisits are the returns to A, and the 50 and 6 hotels of \hotelsim{} and \hotelreal{} with their same-room returns.
Whole houses and hotels are units because most hotel clips contain only one kind of test.
\Cref{fig:sepvsrev} plots the averages of the two factors over these units, whereas the Apart and Ghost columns of \cref{tab:jointparts} weigh every test equally.

\paragraph{Placement.}
The method is aligned to the ground truth on the keyframes of its first visit to the first room, by rotation, scale and translation.
The second room is \emph{placed} on a visit if the median position error of its keyframes is at most 2\,m and their median orientation error at most 20$^\circ$, and a clip is placed if this holds on every visit.

\paragraph{General scenes.}
For $\Cadj$ and $\Crev$, we warp the depth of one frame into another with the method's own poses and compare it with the depth predicted there, $|z-z'|/z'$, using the pinhole intrinsics implied by the method's own point map.
Occluded points are removed. The frame pairs are selected with the ground truth (on 7-Scenes, with proxy depths) and share at least 30\% of their view in both directions: they are one or two keyframes apart for $\Cadj$, and at least 8 keyframes and 3\,m of true path apart for $\Crev$.
We take the median over pairs per clip and then over clips.

ATE is the RMS camera-position error after a similarity alignment of all keyframes, divided by the true path length; the tables give the median over clips.
A run that stops or returns poses for fewer than 90\% of the keyframes has infinite ATE.
Depth error is AbsRel with one median scale per frame, with the median over the frames of a clip and the mean over clips.
Roughness is the median relative second difference of depth on surfaces that are smooth in the ground truth, with the prediction scaled per frame.
\Cref{tab:ordinary} takes its median over the frames of a clip and then over clips; \cref{tab:abl} gives the median over all frames of the ScanNet++ and TUM RGB-D clips pooled.

The depth of 7-Scenes is not aligned with its images; we register it with the calibration that \citet{brachmann2017dsac} released for this dataset, which brings the depth edges to within two pixels of the image edges in six of the seven scenes.
With the registration that is common for this benchmark, whose edges are three to four pixels off, the depth errors of \pithree{} and \ours{} are 2.25\% and 2.22\%, which do not differ significantly, and the depth error of \oursOn{Pi3X} is 1.02--1.04 instead of 0.97--0.99 times that of Pi3X.

\paragraph{Confidence intervals and significance.}
CIs are 95\% percentile intervals of 10{,}000 bootstrap resamples of clusters: houses (\twins{}, \hmnatural{}), recording sessions (\lamarlong{}), segments (LaMAR returns), scenes (ScanNet++), hotels (rendered and real), and videos (TUM RGB-D, ETH3D, 7-Scenes).
Two methods are always compared on the same clips.
A difference is \emph{significant} if its 95\% CI excludes 0, and a ratio if its CI excludes 1.
On general scenes, we use the ratio of the mean depth errors, the ratio of the median roughness and, for $\Cadj$, $\Crev$ and ATE, the median over clips of the ratio per clip, which need not agree with the order of two close medians in the tables (as for $\Crev$ on TUM RGB-D).

\subsection{Baselines}
\label{app:baselines}
\begin{table}[!htb]
\caption{\textbf{Settings of the system baselines.} All use the official code and weights and read every 10\,fps frame; on \hotelreal{}, DROID-SLAM reads every recorded frame. GT intrinsics are those of each clip.}
\label{tab:syssettings}
\centering\footnotesize\setlength{\tabcolsep}{3pt}
\begin{tabular}{@{}llll@{}}
\toprule
System & Intrinsics & Loop closure & Setting \\
\midrule
DROID-SLAM~\citep{teed2021droid} & GT & global bundle adjustment & demonstration settings \\
ORB-SLAM3~\citep{campos2021orbslam3} & GT & yes & monocular, its TUM RGB-D parameters \\
MASt3R-SLAM~\citep{murai2025mast3rslam} & GT & image retrieval & calibrated base configuration \\
VGGT-SLAM 2.0~\citep{maggio2026vggtslam2} & none & image retrieval & submaps of 16 frames \\
VGGT-Long~\citep{deng2026vggtlong} & none & image retrieval & chunks of 60 frames, overlap 30 \\
LoGeR~\citep{zhang2026loger} & none & none & LoGeR$^\star$ variant, windows of 64 frames, overlap 3 \\
ABot-Recon~\citep{han2026abotrecon} & none & none & chained relative poses, 12-frame window \\
\quad w/ loop closure & none & image retrieval & as above, with its loop-closure module \\
LingBot-Map 2.0~\citep{lingbotmap2_2026} & none & none & released streaming base model \\
\bottomrule
\end{tabular}
\end{table}
\Cref{tab:syssettings} gives the settings of the systems.
Their poses are interpolated at our 64 keyframes.
On two long recordings of \hotelreal{}, DROID-SLAM needs more keyframes than its buffer of 1{,}024 holds, so we double the buffer there.
A run is \emph{not finished} if the system stops or times out, or if its poses cover fewer than 90\% of our keyframes; it then counts as a failure in \cref{tab:jointparts}, and its ATE as infinite. In \cref{tab:systems}, collapses of unfinished clips are judged from the poses that the system returns.
On \twins{}, this happens for 111 of the 188 clips with ORB-SLAM3, whose tracking fails on parts of them, for 53 with VGGT-SLAM 2.0 and for 126 with MASt3R-SLAM, which return poses only for their own keyframes.
ORB-SLAM3, MASt3R-SLAM and DROID-SLAM are not deterministic, and we give one run of each.

The models that accept poses use their official code, weights and default settings, and all except Pi3X also read ground-truth intrinsics.
Depth Anything~3 returns the given poses, so we score those that its network predicts.
VPGGT~\citep{wu2026vpggt} is not included, as we found no public code or weights.
\section{Joint Success in Full}
\label{app:joint}
\subsection{All Methods}
\begin{table}[!htb]
\caption{\textbf{Joint success and its parts for all methods.} Apart is the share of clips whose look-alike rooms are all kept apart, Ghost the median ghosting at revisits in cm, and Placed the share of clips whose second room is placed correctly (\cref{app:metrics}). Clips that a system does not finish count as failures; $\infty$ means that more than half of the revisits fail. Bold and underline mark the best two AUC values, without the reference rows in italics; the parts are not marked, as each is easy to get without the other. The last group is ours.}
\label{tab:jointparts}
\centering\footnotesize\setlength{\tabcolsep}{4.5pt}
\begin{tabular}{@{}lccc>{\columncolor[gray]{0.92}}cccc>{\columncolor[gray]{0.92}}cccc>{\columncolor[gray]{0.92}}c@{}}
\toprule
 & \multicolumn{4}{c}{\twins{} (29 houses)} & \multicolumn{4}{c}{\hotelsim{} (50 hotels)} & \multicolumn{4}{c}{\hotelreal{} (6 hotels)} \\
\cmidrule(lr){2-5}\cmidrule(lr){6-9}\cmidrule(l){10-13}
Method & {\scriptsize Apart$\uparrow$} & {\scriptsize Ghost$\downarrow$} & {\scriptsize Placed$\uparrow$} & {\scriptsize AUC$\uparrow$} & {\scriptsize Apart$\uparrow$} & {\scriptsize Ghost$\downarrow$} & {\scriptsize Placed$\uparrow$} & {\scriptsize AUC$\uparrow$} & {\scriptsize Apart$\uparrow$} & {\scriptsize Ghost$\downarrow$} & {\scriptsize Placed$\uparrow$} & {\scriptsize AUC$\uparrow$} \\
\midrule
\pithree{} & 0.01 & 3.5 & 0.00 & 0.00 & 0.17 & 3.8 & 0.01 & 0.14 & 0.08 & 5.4 & 0.00 & 0.03 \\
Pi3X & 0.00 & 2.1 & 0.00 & 0.00 & 0.15 & 2.6 & 0.01 & 0.13 & 0.10 & 4.6 & 0.00 & 0.05 \\
VGGT & 0.00 & 19.5 & 0.00 & 0.00 & 0.08 & 18.2 & 0.00 & 0.04 & 0.00 & 35.0 & 0.00 & 0.00 \\
MapAnything & 0.00 & 2.8 & 0.00 & 0.00 & 0.05 & 5.5 & 0.00 & 0.04 & 0.00 & 6.3 & 0.00 & 0.00 \\
Pi3X (w/ odometry) & 0.33 & 73.0 & 0.30 & 0.12 & 0.73 & 9.0 & 0.52 & 0.50 & 0.83 & 73.1 & 0.50 & 0.11 \\
MapAnything (w/ odometry) & 0.88 & 133.1 & 0.89 & 0.06 & 1.00 & 77.4 & 0.93 & 0.10 & 1.00 & 227.9 & 0.58 & 0.00 \\
Depth Anything 3 (w/ odometry) & 0.88 & 148.5 & 0.94 & 0.05 & 1.00 & 86.7 & 0.92 & 0.09 & 1.00 & 204.9 & 0.58 & 0.01 \\
OmniVGGT (w/ odometry) & 0.84 & 109.0 & 0.65 & 0.06 & 0.93 & 81.2 & 0.69 & 0.08 & 1.00 & 90.2 & 0.53 & 0.03 \\
Robust3R (w/ odometry) & 0.87 & 126.5 & 0.60 & 0.01 & 0.99 & 88.9 & 0.79 & 0.05 & 1.00 & 218.2 & 0.58 & 0.00 \\
WorldMirror (w/ odometry) & 0.88 & 10.4 & 0.79 & 0.54 & 0.94 & 5.5 & 0.67 & 0.67 & 1.00 & 101.0 & 0.68 & 0.11 \\
\midrule
\textit{\pithree{}, all frames} & \textit{0.01} & \textit{3.4} & \textit{0.00} & \textit{0.01} & \textit{0.16} & \textit{3.8} & \textit{0.01} & \textit{0.13} & \textit{0.08} & \textit{5.3} & \textit{0.03} & \textit{0.03} \\
\textit{Odometry} & \textit{0.88} & \textit{141.9} & \textit{0.89} & \textit{0.03} & \textit{1.00} & \textit{89.4} & \textit{0.93} & \textit{0.05} & \textit{1.00} & \textit{238.5} & \textit{0.58} & \textit{0.01} \\
\textit{Pi3X (w/ GT poses)} & \textit{0.34} & \textit{47.9} & \textit{0.21} & \textit{0.17} & \textit{0.72} & \textit{3.0} & \textit{0.54} & \textit{0.62} & \textit{0.83} & \textit{9.6} & \textit{0.60} & \textit{0.48} \\
\midrule
DROID-SLAM & 0.95 & 10.9 & 0.79 & 0.57 & 0.75 & 411.0 & 0.50 & 0.04 & 1.00 & 5.7 & 0.80 & 0.47 \\
ABot-Recon & 1.00 & 132.8 & 0.93 & 0.00 & 1.00 & 77.9 & 0.92 & 0.06 & 1.00 & 171.3 & 0.60 & 0.00 \\
\quad w/ loop closure & 1.00 & 153.1 & 0.91 & 0.00 & 0.96 & 75.8 & 0.73 & 0.07 & 1.00 & 143.6 & 0.60 & 0.00 \\
ORB-SLAM3 & 0.04 & $\infty$ & 0.03 & 0.00 & 0.03 & $\infty$ & 0.01 & 0.00 & 0.10 & $\infty$ & 0.00 & 0.01 \\
MASt3R-SLAM & 0.16 & $\infty$ & 0.07 & 0.01 & 0.38 & $\infty$ & 0.20 & 0.01 & 0.13 & $\infty$ & 0.13 & 0.00 \\
VGGT-SLAM 2.0 & 0.34 & 501.8 & 0.36 & 0.02 & 0.46 & 151.0 & 0.20 & 0.07 & 0.43 & 1015.2 & 0.20 & 0.10 \\
VGGT-Long & 0.30 & 281.0 & 0.15 & 0.02 & 0.46 & 71.6 & 0.30 & 0.10 & 0.75 & 46.0 & 0.28 & 0.23 \\
LoGeR & 0.91 & 82.1 & 0.91 & 0.07 & 0.86 & 123.0 & 0.60 & 0.03 & 0.75 & 307.7 & 0.43 & 0.00 \\
LingBot-Map 2.0 & 0.34 & 12.6 & 0.27 & 0.18 & 0.41 & 11.5 & 0.25 & 0.28 & 0.48 & 29.9 & 0.40 & 0.26 \\
\midrule
\ours{} & 0.85 & 6.1 & 0.90 & \underline{0.72} & 0.99 & 3.9 & 0.95 & \underline{0.87} & 1.00 & 9.3 & 0.78 & \underline{0.79} \\
\oursOn{Pi3X} & 0.87 & 4.6 & 0.91 & \textbf{0.76} & 0.99 & 2.9 & 0.97 & \textbf{0.90} & 1.00 & 7.5 & 0.86 & \textbf{0.83} \\
\oursOn{VGGT} & 0.87 & 9.6 & 0.82 & 0.67 & 0.95 & 6.8 & 0.84 & 0.78 & 1.00 & 14.3 & 0.73 & 0.68 \\
\oursOn{MapAnything} & 0.81 & 8.9 & 0.77 & 0.65 & 0.96 & 6.5 & 0.82 & 0.80 & 1.00 & 8.8 & 0.74 & 0.75 \\
\bottomrule
\end{tabular}
\end{table}
Every run of \ours{} is above \pithree{} on all three benchmarks: its joint success AUC is higher by 0.70--0.74 on \twins{}, 0.73--0.74 on \hotelsim{} and 0.71--0.79 on \hotelreal{}, with 95\% CIs that exclude 0.
Every run on the other three base models is also above \pithree{} on all three benchmarks, with 95\% CIs that exclude 0.

Rooms that are kept apart are not always placed correctly.
On \hotelreal{}, the odometry and ABot-Recon keep all look-alike rooms apart but place the second room correctly in only 58\% and 60\% of the clips, against 78\% for \ours{} and 80\% for DROID-SLAM.

\paragraph{SLAM and streaming systems.}
\label{app:hotelreturns}
Among the systems, DROID-SLAM is the strongest on \twins{} and \hotelreal{}, but its scale is not stable.
On \hotelreal{}, it closes 15 of the 25 returns to within 50\,cm, and each run of \ours{} closes at least 24.
DROID-SLAM misses the return of all six single-room walks by more than 2\,m, whereas every run of \ours{} stays within 17\,cm; one of these walks is the only return of hotel 6, where DROID-SLAM therefore scores 0.
On four of them, the size of its reconstruction changes by a factor of 4.7 to 63 between the two visits.
On \hotelsim{}, its scale changes by more than a factor of 1.2 between the two visits of 131 of the 150 returns, and it misplaces all of these.

ORB-SLAM3 and MASt3R-SLAM leave most clips unfinished (\cref{app:baselines}), and VGGT-SLAM 2.0 and VGGT-Long merge many rooms and displace many revisits.
None of the four exceeds an AUC of 0.10 on the two rendered benchmarks (\twins{} and \hotelsim{}) or 0.23 on \hotelreal{}.
The loop closure of ABot-Recon accepts loops on 185 of the 188 twin clips, but in the median clip it moves no pose by more than 0.7\% of the path length, so revisits stay displaced.

\subsection{Training Runs and Tolerances}
\label{app:runs}
\begin{figure}[!htb]
\centering
\includegraphics[width=\textwidth]{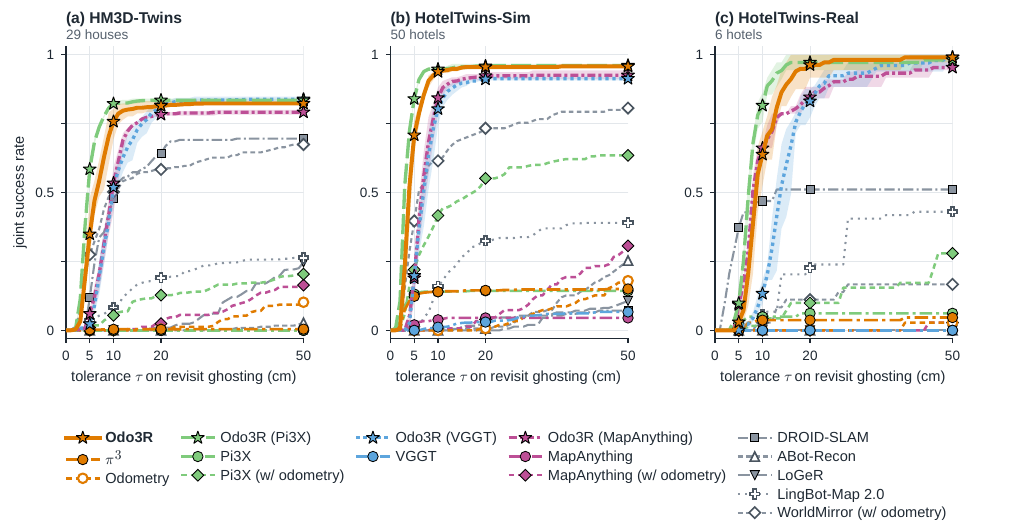}
\caption{\textbf{Joint success against the tolerance $\tau$.} Colour marks the base model and grey the other methods. For the four versions of \ours{}, the line is the mean of three runs and the band their range.}
\label{fig:jointcurve}
\end{figure}

\Cref{tab:jointruns} gives the joint success AUC of each training run.
\Cref{fig:jointcurve} shows the joint success rate over the tolerance $\tau$.
Most baselines that keep the rooms apart fail at every tolerance up to 20\,cm, as their second visit is displaced by more.
At 5\,cm on \hotelreal{}, DROID-SLAM is more precise, with a joint success rate of 0.37 against 0.03 for \ours{}; at 10\,cm, the rates are 0.47 and 0.64.
\begin{table}[!htb]
\caption{\textbf{Joint success AUC of each training run.} \Cref{tab:joint} gives the means.}
\label{tab:jointruns}
\centering\footnotesize\setlength{\tabcolsep}{5pt}
\begin{tabular}{@{}lccccccccc@{}}
\toprule
 & \multicolumn{3}{c}{\twins{}} & \multicolumn{3}{c}{\hotelsim{}} & \multicolumn{3}{c}{\hotelreal{}} \\
\cmidrule(lr){2-4}\cmidrule(lr){5-7}\cmidrule(l){8-10}
Run & 1 & 2 & 3 & 1 & 2 & 3 & 1 & 2 & 3 \\
\midrule
\ours{} & 0.71 & 0.74 & 0.70 & 0.87 & 0.88 & 0.87 & 0.75 & 0.82 & 0.81 \\
\oursOn{Pi3X} & 0.76 & 0.76 & 0.75 & 0.90 & 0.89 & 0.90 & 0.85 & 0.80 & 0.83 \\
\oursOn{VGGT} & 0.68 & 0.65 & 0.67 & 0.79 & 0.77 & 0.78 & 0.64 & 0.71 & 0.70 \\
\oursOn{MapAnything} & 0.65 & 0.65 & 0.64 & 0.80 & 0.81 & 0.78 & 0.76 & 0.76 & 0.73 \\
\bottomrule
\end{tabular}
\end{table}

\subsection{Existing Models Given Every Frame or Poses}
\label{app:systems}
\paragraph{Every frame.}
Reading every frame does not prevent merges or collapse.
We give \pithree{} and VGGT every frame of a clip (616--1{,}366 frames on \twins{} and 586--1{,}199 on \lamarlong{}), in order, in one forward pass, and score them on the same 64 keyframes.
\pithree{} still merges 186 of the 188 twin clips and collapses 32 \lamarlong{} clips; VGGT merges all 188 and collapses 128.

\paragraph{Poses.}
\label{app:poseinput}
\Cref{tab:jointparts} contains six existing models that accept poses, given the odometry, and \cref{tab:poseinput} the same models given ground-truth poses.
Pi3X merges most twin clips even with ground-truth poses.
MapAnything, Depth Anything~3~\citep{lin2025da3}, OmniVGGT~\citep{peng2026omnivggt} and Robust3R~\citep{robust3r2026} keep all or nearly all rooms apart with ground-truth poses.
With the odometry, however, their second visits are displaced by 77\,cm or more in the median, and they merge every twin clip that the odometry merges.

WorldMirror~\citep{liu2026worldmirror} merges these clips as well but corrects small drifts at revisits.
The share of returns that it brings within 50\,cm falls with the drift: on the two rendered benchmarks, it is 100\% where the odometry ghosts by less than 1\,m, 91--92\% from 1 to 2\,m, 23--31\% from 2 to 4\,m, and zero beyond.
On \hotelreal{}, WorldMirror brings all 3 returns below 1\,m within 50\,cm, 2 of the 6 from 1 to 2\,m, and none of the 16 beyond.
Its joint success with the odometry is significantly lower than ours on all three benchmarks.
Given ground-truth poses, WorldMirror, MapAnything and Depth Anything~3 reach a higher AUC than \ours{} (0.91, 0.90 and 0.89 against 0.85), but they do not correct a large drift.
\begin{table}[!htb]
\caption{\textbf{Models that accept poses, given ground-truth poses} on \twins{}, with the measures of \cref{tab:jointparts}, which has their results with the odometry. \ours{} is the mean of three runs.}
\label{tab:poseinput}
\centering\footnotesize\setlength{\tabcolsep}{4.5pt}
\begin{tabular}{@{}lccccccc@{}}
\toprule
Given ground-truth poses & Pi3X & MapAnything & Depth Anything 3 & OmniVGGT & Robust3R & WorldMirror & \ours{} \\
\midrule
Apart$\uparrow$ & 0.34 & 1.00 & 1.00 & 0.96 & 1.00 & 1.00 & 0.97 \\
Ghost$\downarrow$ & 47.9 & 4.8 & 5.1 & 18.4 & 23.4 & 3.4 & 5.2 \\
\rowcolor{ourrow} AUC$\uparrow$ & 0.17 & 0.90 & 0.89 & 0.53 & 0.54 & \textbf{0.91} & 0.85 \\
\bottomrule
\end{tabular}
\end{table}

\section{Shifting the Injected Poses}
\label{app:drift}
\begin{figure*}[!htb]
\centering
\includegraphics[width=0.95\textwidth]{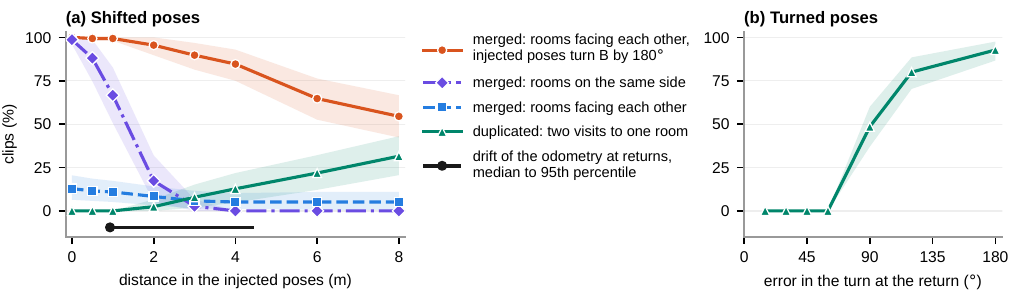}
\caption{\textbf{Response of \ours{} to shifted (a) or turned (b) poses}, injected instead of the odometry, with the images unchanged (means of three runs, 95\% CIs over houses and hotels). The injected poses keep the true headings in (a) except in the first curve.}
\label{fig:drift}
\end{figure*}

\Cref{fig:drift} extends the experiment of \cref{fig:trust}.
We take 132 clips of the two rendered benchmarks (25 with two rooms on the same side of a corridor, 52 with two facing rooms and 55 with two visits to one room), inject ground-truth poses instead of the odometry, and move one room, or the second visit to a room, to a chosen distance; the images stay the same.
Appearance suggests that the surfaces of the second room or visit lie where the camera saw the first one, and the injected poses place them elsewhere. We align the output on the first visit and project the displacement of these surfaces from the first place onto the displacement in the injected poses. If the ratio of the two is below 0.5, the rooms count as merged, or the two visits as one; otherwise, the rooms stay apart, or the revisited room is duplicated.
This rule tells which cue wins, not how exact the output is.

Rooms that face each other across the corridor stay apart in at least 87\% of 52 clips at any distance; if the injected poses also turn the second room to the heading of the first, 85\% merge at 4\,m and 54\% at 8\,m.

At revisits, \ours{} corrects 98\% of the shifts of 2\,m and 68\% of those of 8\,m, and all turn errors up to 60$^\circ$ but only half of those of 90$^\circ$.
Our odometry is off by a median of 0.9\,m at the returns of \hotelsim{}, with a 95th percentile of 4.4\,m.

\FloatBarrier
\section{Long Walks and Similar Rooms}
\label{app:basemodels}
\begin{figure*}[!htb]
\centering
\includegraphics[width=0.81\textwidth]{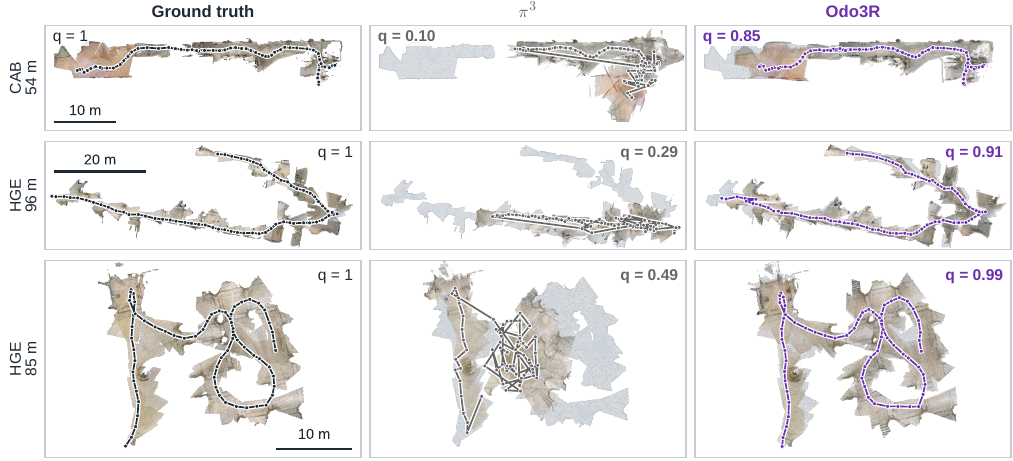}
\caption{\textbf{\lamarlong{} clips collapsed by \pithree{}, seen from above}: those with the smallest, median and largest $q$ of \pithree{} between the first and the last third (\cref{sec:setup}). Labels give the building and the path length, light grey marks the ground truth, and \ours{} is run 1, its median run by ATE.}
\label{fig:lamarpc}
\end{figure*}

\Cref{tab:bases} extends \cref{tab:merge} to all four base models.
Our training removes most merges and collapses on each of them and lowers the ghosting on LaMAR returns.
Only 17 returns have enough overlap to measure ghosting, so the medians are uncertain: the 95\% CI is [10.8, 89.3]\,cm for \pithree{}, and [5.7, 17.1], [5.6, 31.5] and [7.3, 46.6]\,cm for the three runs of \ours{}.
On \lamarlong{} (\cref{tab:systems,fig:lamarpc}), the median ATE of \ours{} (0.90\%) is close to that of the odometry (0.84\%) and of LingBot-Map 2.0 (0.92\%).
\begin{table}[!htb]
\begin{minipage}[t]{0.60\textwidth}
\caption{\textbf{\ours{} on four base models.} Clips merged on \twins{} (of 188) and \hmnatural{} (of 54), clips collapsed on \lamarlong{} (of 172), and median ghosting on LaMAR returns. Rows marked $\dagger$ give the mean (range) of three runs. At $392{\times}518$, VGGT reads portrait frames cropped to a square, as in its official preprocessing.}
\label{tab:bases}
\centering\footnotesize\setlength{\tabcolsep}{2pt}
\begin{tabular}{@{}lcccc@{}}
\toprule
 & {\scriptsize\twins{}} & {\scriptsize\hmnatural{}} & {\scriptsize\lamarlong{}} & {\scriptsize LaMAR returns} \\
Method & {\scriptsize Merged$\downarrow$} & {\scriptsize Merged$\downarrow$} & {\scriptsize Collapsed$\downarrow$} & {\scriptsize Ghost$\downarrow$ (cm)} \\
\midrule
\pithree{} & 187 & 10 & 39 & 18.1 \\
\oursOn{\pithree{}}$^\dagger$ & 27.7 {\scriptsize(25--29)} & 0 & 0 & 8.9 {\scriptsize(8.4--9.2)} \\
\midrule
Pi3X & 188 & 4 & 34 & 13.4 \\
\oursOn{Pi3X}$^\dagger$ & 25.3 {\scriptsize(24--28)} & 0 & 0 & 11.3 {\scriptsize(10.1--13.2)} \\
\midrule
VGGT, $294{\times}392$ & 188 & 26 & 124 & 141.8 \\
VGGT, $392{\times}518$ & 184 & 15 & 93 & 29.0 \\
\oursOn{VGGT}, $294{\times}392^\dagger$ & 24.7 {\scriptsize(22--28)} & 0 & 3.3 {\scriptsize(3--4)} & 24.1 {\scriptsize(20.1--26.9)} \\
\oursOn{VGGT}, $392{\times}518$ & 23 & 0 & 6 & 15.0 \\
\midrule
MapAnything & 188 & 8 & 71 & 19.4 \\
\oursOn{MapAnything}$^\dagger$ & 35.3 {\scriptsize(33--38)} & 0 & 3.0 {\scriptsize(2--4)} & 14.5 {\scriptsize(12.1--17.0)} \\
\bottomrule
\end{tabular}
\end{minipage}\hfill
\begin{minipage}[t]{0.375\textwidth}
\caption{\textbf{Systems, and models given every frame, on \lamarlong{}} (172 clips). ATE is the median in \% of the path length, $\infty$ if over half of the clips are not finished.}
\label{tab:systems}
\centering\footnotesize\setlength{\tabcolsep}{4pt}
\begin{tabular}{@{}lcc@{}}
\toprule
Method & {\scriptsize Collapsed$\downarrow$} & {\scriptsize ATE$\downarrow$ (\%)} \\
\midrule
\pithree{} & 39 & 3.67 \\
\ours{} & 0 & 0.90 \\
\midrule
\pithree{}, all frames & 32 & 2.83 \\
VGGT, all frames & 128 & 17.06 \\
\midrule
\textit{Odometry} & 0 & 0.84 \\
DROID-SLAM & 1 & 2.08 \\
ORB-SLAM3 & 87 & $\infty$ \\
MASt3R-SLAM & 46 & $\infty$ \\
VGGT-SLAM 2.0 & 11 & $\infty$ \\
VGGT-Long & 2 & 2.46 \\
LoGeR & 0 & 1.74 \\
ABot-Recon & 0 & 1.48 \\
\quad w/ loop closure & 0 & 1.57 \\
LingBot-Map 2.0 & 2 & 0.92 \\
\bottomrule
\end{tabular}
\end{minipage}
\end{table}

\paragraph{Longer recordings.}
\label{app:long}
We also reconstruct 39 whole LaMAR recordings of 3 to 11 minutes, some of which change floors or turn back, again from 64 keyframes.
We cut each into segments of 30\,s and compute $q$ (\cref{eq:q}) for the 1{,}640 pairs of segments whose centroids lie at least 8\,m apart, that never come within 2\,m of each other, and that have at least 10 keyframe pairs.
\pithree{} places 42\% of them at less than half their true distance, \ours{} 6\% and the odometry 1.5\%; the median ATE is 10.9\%, 3.2\% and 2.9\%.
With 256 keyframes, \ours{} improves to 4.5\% and an ATE of 2.7\%.

\section{General Scenes}
\label{app:confirm}
\Cref{tab:genratios} compares \ours{} with its base model on each dataset.
With \pithree{} as the base, depth and ATE improve significantly in every run on ScanNet++, as does ATE on TUM RGB-D, and the reprojection errors rise significantly in some runs on TUM RGB-D and ETH3D.
The better depth on 7-Scenes depends on our registration of the ground truth (\cref{app:metrics}).
With Pi3X, the depth error on ETH3D is significantly higher (2.99\% against 2.36\%).
The low ratios of VGGT partly reflect the resolution of $294{\times}392$ at which we run it: on ScanNet++, its $\Cadj$ is 4.14\% and that of \oursOn{VGGT} 1.20\%, but at its native $392{\times}518$, VGGT itself reaches 0.88\%.
\begin{table}[!htb]
\caption{\textbf{\ours{} against its base model on general scenes}: ratios on the same clips, as the range over three training runs. An arrow gives the number of runs whose 95\% CI lies entirely below ($\downarrow$, better) or above ($\uparrow$, worse) 1; $\downarrow$3 stands for all three runs.}
\label{tab:genratios}
\centering\footnotesize\setlength{\tabcolsep}{6pt}
\begin{tabular}{@{}lccccc@{}}
\toprule
Data & Depth & ATE & $\Cadj$ & $\Crev$ & Roughness \\
\midrule
\multicolumn{6}{@{}l}{\emph{\ours{} / \pithree{}}} \\
ScanNet++ & 0.86--0.89 {\scriptsize$\downarrow$3} & 0.50--0.52 {\scriptsize$\downarrow$3} & 0.91--0.98 {\scriptsize$\downarrow$1} & 0.93--1.02 & 0.95--0.97 {\scriptsize$\downarrow$3} \\
TUM RGB-D & 0.90--0.95 & 0.77--0.87 {\scriptsize$\downarrow$3} & 1.06--1.08 {\scriptsize$\uparrow$2} & 1.12--1.17 {\scriptsize$\uparrow$1} & 1.02--1.04 {\scriptsize$\uparrow$2} \\
ETH3D & 0.92--1.00 & 0.86--0.89 & 1.04--1.20 & 1.08--1.37 {\scriptsize$\uparrow$2} & 1.01--1.03 {\scriptsize$\uparrow$1} \\
7-Scenes & 0.87--0.90 {\scriptsize$\downarrow$3} & 0.98--1.10 & 0.97--1.02 & 1.05--1.08 & 1.02--1.03 \\
\midrule
\multicolumn{6}{@{}l}{\emph{\oursOn{Pi3X} / Pi3X}} \\
ScanNet++ & 0.92 {\scriptsize$\downarrow$3} & 0.81 {\scriptsize$\downarrow$3} & 0.95--0.96 {\scriptsize$\downarrow$1} & 0.98--0.99 & 1.02--1.03 \\
TUM RGB-D & 1.02--1.04 & 0.81--0.84 {\scriptsize$\downarrow$3} & 0.95--0.97 {\scriptsize$\downarrow$1} & 1.06--1.08 & 0.98--1.00 \\
ETH3D & 1.24--1.29 {\scriptsize$\uparrow$3} & 0.81--0.87 & 0.85--0.88 {\scriptsize$\downarrow$3} & 1.09--1.19 & 0.98--1.04 \\
7-Scenes & 0.97--0.99 & 0.99--1.00 & 0.92 {\scriptsize$\downarrow$3} & 0.87--0.90 & 0.99--1.00 \\
\midrule
\multicolumn{6}{@{}l}{\emph{\oursOn{VGGT} / VGGT, $294{\times}392$}} \\
ScanNet++ & 0.87--0.88 {\scriptsize$\downarrow$3} & 0.41--0.44 {\scriptsize$\downarrow$3} & 0.28--0.30 {\scriptsize$\downarrow$3} & 0.28--0.35 {\scriptsize$\downarrow$3} & 0.83--0.88 {\scriptsize$\downarrow$3} \\
TUM RGB-D & 0.51--0.55 {\scriptsize$\downarrow$3} & 0.64--0.76 {\scriptsize$\downarrow$3} & 0.46--0.47 {\scriptsize$\downarrow$3} & 0.54--0.60 {\scriptsize$\downarrow$3} & 0.75--0.83 {\scriptsize$\downarrow$3} \\
ETH3D & 1.00--1.18 & 0.91--1.40 & 0.73--0.85 {\scriptsize$\downarrow$2} & 0.87--0.94 & 0.93--0.97 \\
7-Scenes & 0.63--0.68 {\scriptsize$\downarrow$3} & 0.93--1.01 {\scriptsize$\downarrow$1} & 0.41--0.44 {\scriptsize$\downarrow$3} & 0.36--0.43 {\scriptsize$\downarrow$3} & 0.72--0.80 {\scriptsize$\downarrow$3} \\
\midrule
\multicolumn{6}{@{}l}{\emph{\oursOn{MapAnything} / MapAnything}} \\
ScanNet++ & 0.99--1.01 & 0.94--0.99 {\scriptsize$\downarrow$2} & 0.86--0.89 {\scriptsize$\downarrow$3} & 0.89--1.07 {\scriptsize$\downarrow$1} & 0.99--1.01 \\
TUM RGB-D & 0.85--0.88 {\scriptsize$\downarrow$3} & 0.83--0.85 {\scriptsize$\downarrow$2} & 0.43--0.56 {\scriptsize$\downarrow$3} & 0.58--0.76 {\scriptsize$\downarrow$3} & 0.92--0.94 {\scriptsize$\downarrow$3} \\
ETH3D & 0.88--0.91 {\scriptsize$\downarrow$3} & 0.61--0.70 {\scriptsize$\downarrow$2} & 0.61--0.75 {\scriptsize$\downarrow$3} & 0.83--1.07 & 0.78--0.81 {\scriptsize$\downarrow$3} \\
7-Scenes & 0.94--0.97 {\scriptsize$\downarrow$2} & 0.99--1.01 & 0.70--0.78 {\scriptsize$\downarrow$3} & 0.86--0.98 & 1.05--1.07 {\scriptsize$\uparrow$2} \\
\bottomrule
\end{tabular}
\end{table}

\section{Ablations}
\label{app:ablations}
\subsection{Variants}
\label{app:variants}
The variants of \cref{tab:abl} are trained like \ours{} except for the change named. Where clips are removed, the shares of the other rendered clips are scaled up in proportion.
\begin{itemize}
\setlength{\itemsep}{1pt}\setlength{\parskip}{0pt}
\item \emph{w/o odometry}: the identity replaces every odometry pose in the blocks, so all heads attend by appearance only.
\item \emph{w/o in-clip twin pairs}: all clips with a look-alike pair inside them (copied rooms, photoreal twins and twin clips of the hotel floors) are removed; \emph{w/o copied rooms} and \emph{w/o photoreal twins} remove only the twin clips of the named source.
\item \emph{w/o training hotels}: all clips of the hotel floors are removed, including their returns and controls.
\item \emph{w/o revisits}: each training clip is cut to its longest part without a return to a place that had left the view; clips that become too short and the clips made to show returns are removed.
\item \emph{w/o drift in training}: every training clip uses uncorrupted ground-truth poses instead of the odometry. At inference, the model still reads the odometry.
\item \emph{w/o real depth}: the real clips enter only the losses that do not need their LiDAR depth.
\item \emph{w/o point losses}: $\lambda_d$, $\lambda_a$ and $\lambda_x$ are zero.
\item \emph{Point losses via frozen branch}: no copy is trained, and the depth, point and anchor losses reach the blocks through the frozen point branch of \pithree{}.
\end{itemize}

\subsection{Significance and Point Branch}
\label{app:ablpaired}
\begin{table}[!htb]
\caption{\textbf{Differences between the variants of \cref{tab:abl} and \ours{}}, with 95\% CIs. Left: share of \twins{} clips merged, means of three runs. Right: joint success AUC of run 1 against run 1 of \ours{} (same seed), or of the means of three runs where marked $^\dagger$. One row compares with the control run described in the text. More digits are given where two hide the sign of a bound.}
\label{tab:ablpaired}\label{tab:abldata}
\centering\scriptsize\setlength{\tabcolsep}{3pt}
\begin{tabular}{@{}lc@{}}
\toprule
 \\
Variant (three runs) & Change in merged share \\
\midrule
w/o odometry & +0.85 {\scriptsize[+0.74, +0.95]} \\
w/o in-clip twin pairs & +0.47 {\scriptsize[+0.36, +0.58]} \\
w/o drift in training & $-$0.02 {\scriptsize[$-$0.05, $-$0.01]} \\
w/o real depth & +0.08 {\scriptsize[+0.04, +0.13]} \\
w/o point losses & +0.03 {\scriptsize[+0.004, +0.06]} \\
Point losses via frozen branch & +0.16 {\scriptsize[+0.09, +0.23]} \\
\bottomrule
\end{tabular}\hfill
\begin{tabular}{@{}lccc@{}}
\toprule
 & \multicolumn{3}{c}{Change in joint success AUC} \\
\cmidrule(l){2-4}
Variant & \twins{} & \hotelsim{} & \hotelreal{} \\
\midrule
w/o in-clip twin pairs & $-$0.34 {\scriptsize[$-$0.47, $-$0.23]} & $-$0.26 {\scriptsize[$-$0.33, $-$0.19]} & $-$0.180 {\scriptsize[$-$0.373, +0.003]} \\
\quad w/o copied rooms & $-$0.22 {\scriptsize[$-$0.33, $-$0.12]} & +0.01 {\scriptsize[$-$0.01, +0.02]} & +0.043 {\scriptsize[+0.005, +0.082]} \\
\quad w/o photoreal twins & $-$0.17 {\scriptsize[$-$0.28, $-$0.07]} & 0.00 {\scriptsize[$-$0.03, +0.01]} & +0.01 {\scriptsize[$-$0.07, +0.08]} \\
w/o training hotels & $-$0.038 {\scriptsize[$-$0.082, +0.002]} & $-$0.16 {\scriptsize[$-$0.22, $-$0.11]} & +0.04 {\scriptsize[$-$0.01, +0.10]} \\
w/o revisits & $-$0.13 {\scriptsize[$-$0.21, $-$0.06]} & $-$0.07 {\scriptsize[$-$0.10, $-$0.04]} & $-$0.08 {\scriptsize[$-$0.15, $-$0.01]} \\
\quad against its control & $-$0.15 {\scriptsize[$-$0.24, $-$0.08]} & $-$0.05 {\scriptsize[$-$0.08, $-$0.02]} & $-$0.12 {\scriptsize[$-$0.21, $-$0.03]} \\
w/o drift in training\smash{$^\dagger$} & $-$0.026 {\scriptsize[$-$0.053, +0.0004]} & $-$0.09 {\scriptsize[$-$0.11, $-$0.07]} & $-$0.36 {\scriptsize[$-$0.48, $-$0.27]} \\
\bottomrule
\end{tabular}
\end{table}
Of the variants that we trained three times (\cref{tab:ablpaired}, left), all but the one without drift in training merge significantly more twin clips, though only slightly more without the point losses.

\paragraph{Training data.}
Training without drift does not increase the number of merged rooms on any benchmark, but the median ghosting, averaged over three runs, rises from 6.1, 3.9 and 9.3\,cm to 8.4, 7.5 and 23.6\,cm on \twins{}, \hotelsim{} and \hotelreal{}.
We compare the next two variants with run 1 of \ours{}. Without the training hotels, the share of clips that keep their look-alike rooms apart falls from 1.00 to 0.82 on \hotelsim{} and stays at 1.00 on \hotelreal{}.
Without revisits in training, it falls from 0.85, 1.00 and 1.00 to 0.72, 0.94 and 0.95 on the three benchmarks, and the median ghosting rises from 6.7, 4.4 and 10.3\,cm to 9.0, 4.8 and 12.8\,cm.
The shorter clips do not explain this: a control run with clips of similar length from the same trajectories, of which 77\% instead of 1\% contain a return, stays within 0.05 of the AUC of run 1, and the variant without revisits is significantly below this control on all three benchmarks. The two also differ in their odometry, whose median drift is 24\% larger in the clips of the control.

\paragraph{Point branch.}
\label{app:onestage}
\ours{} decodes with the frozen point branch of \pithree{} because the copy trained with the blocks gives rough point maps.
In run 1, those of the copy are 2.26 times as rough as those of \pithree{} on ScanNet++ and TUM RGB-D frames, against 0.98 for the frozen branch, although the depth and reprojection errors of the copy on ScanNet++ are slightly lower.

\subsection{Other Pose Sources}
\label{app:sources}
The last three rows of \cref{tab:abl} change only the input poses of the three trained runs.
The \emph{ABot-Recon poses} are those without loop closure.
On \twins{}, their advantage comes almost entirely from the 23 clips in which our odometry itself merges the two rooms; on LaMAR and ScanNet++, they are less accurate than our odometry, and \ours{} performs the same with either.
The \emph{denser odometry} uses a stride of $\Delta=4$ frames.
Its windows are first chained as in \cref{app:impl}, which gives each of them its scale, and windows in which two adjacent frames differ by more than 45$^\circ$ in rotation are left out.
Each adjacent-frame motion is then the median over the remaining windows that contain both frames (all windows if none remains), with an $L_1$ median of the rotations and a per-axis median of the rescaled translations.
The \emph{ground-truth poses} are interpolated where a frame has none; on \hotelreal{}, they are the poses of the reference (\cref{app:hotels}).

Two further sources show what \ours{} can and cannot correct.
On LaMAR returns, the ARKit poses of the phone work as well as our odometry, with a median ghosting of 8.2 against 8.9\,cm.
With the poses of DROID-SLAM, the joint success AUC is 0.77 instead of 0.72 on \twins{}, but on \hotelreal{}, where the scale of DROID-SLAM breaks between visits (\cref{app:hotelreturns}), it falls from 0.79 to 0.57 [0.32, 0.77], still above the 0.47 of DROID-SLAM itself.
\ours{} thus corrects an input that drifts, but not one whose scale breaks.

\paragraph{Odometry from the other base models.}
In all other experiments, the versions on other base models read our odometry, which \pithree{} computes, so that they differ only in the base model.
When each base model computes the odometry itself, without retraining, every version stays far above its base model alone (\cref{tab:jointparts,tab:selfodo}).
On \twins{} and \hotelreal{}, \oursOn{Pi3X} performs as well as with our odometry, \oursOn{MapAnything} is lower, though not significantly, and \oursOn{VGGT} is significantly lower, as the odometry of VGGT drifts more.
On \hotelsim{}, all three are significantly lower: when the camera turns round in the corridor, the odometry misjudges the turn by more than $30^\circ$ in 13 (Pi3X), 38 (MapAnything) and 86 (VGGT) of the 350 clips, against 9 for \pithree{}, and \ours{} mostly follows it.
\begin{table}[!htb]
\caption{\textbf{Each base model as its own odometry}, without retraining: joint success AUC with 95\% CIs, means of three runs. The last column is the ATE of the input odometry itself on \twins{}.}
\label{tab:selfodo}
\centering\footnotesize\setlength{\tabcolsep}{5pt}
\begin{tabular}{@{}llcccc@{}}
\toprule
Model & Odometry computed by & \twins{}$\uparrow$ & \hotelsim{}$\uparrow$ & \hotelreal{}$\uparrow$ & Odometry ATE$\downarrow$ (\%) \\
\midrule
\oursOn{Pi3X} & \pithree{} & 0.76 {\scriptsize[0.64, 0.86]} & 0.90 {\scriptsize[0.87, 0.92]} & 0.83 {\scriptsize[0.77, 0.86]} & 1.39 \\
\oursOn{Pi3X} & Pi3X & 0.79 {\scriptsize[0.68, 0.87]} & 0.83 {\scriptsize[0.78, 0.87]} & 0.84 {\scriptsize[0.80, 0.87]} & 1.13 \\
\midrule
\oursOn{MapAnything} & \pithree{} & 0.65 {\scriptsize[0.54, 0.75]} & 0.80 {\scriptsize[0.77, 0.83]} & 0.75 {\scriptsize[0.64, 0.83]} & 1.39 \\
\oursOn{MapAnything} & MapAnything & 0.60 {\scriptsize[0.49, 0.69]} & 0.64 {\scriptsize[0.59, 0.69]} & 0.64 {\scriptsize[0.48, 0.78]} & 1.35 \\
\midrule
\oursOn{VGGT} & \pithree{} & 0.67 {\scriptsize[0.57, 0.76]} & 0.78 {\scriptsize[0.75, 0.81]} & 0.68 {\scriptsize[0.64, 0.72]} & 1.39 \\
\oursOn{VGGT} & VGGT & 0.48 {\scriptsize[0.37, 0.59]} & 0.44 {\scriptsize[0.40, 0.49]} & 0.30 {\scriptsize[0.14, 0.47]} & 3.93 \\
\bottomrule
\end{tabular}
\end{table}

\section{Further Reconstructions}
\label{app:qual}
\begin{figure*}[!htb]
\centering
\includegraphics[width=0.66\textwidth]{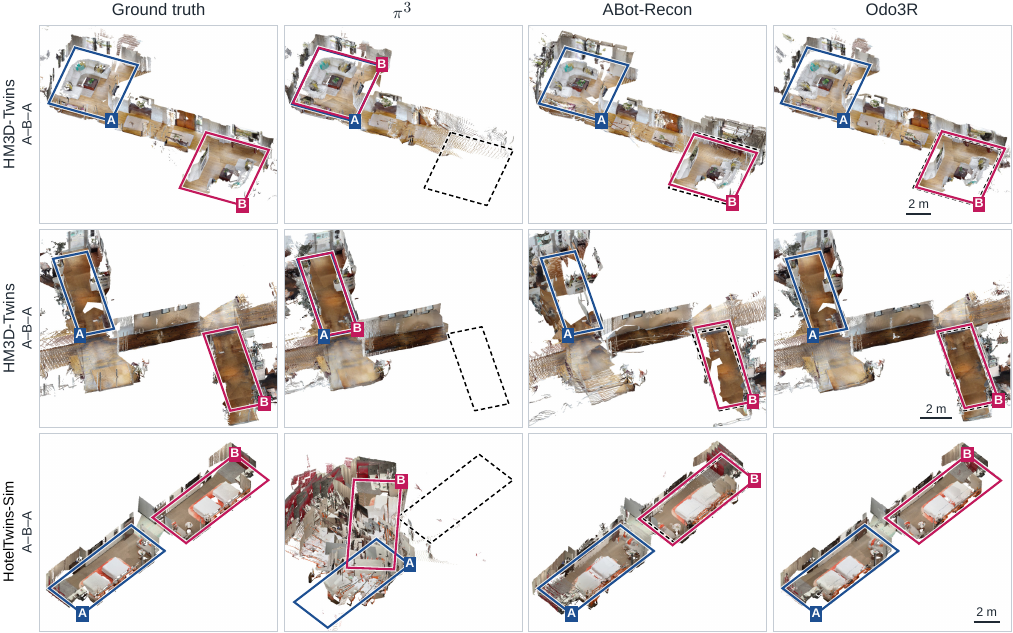}
\caption{\textbf{Rendered benchmarks in the colours of the frames}, without ceilings. Solid outlines show where a method puts A and B, the dashed one the true place of B. Rows: the \twins{} clips at the median and the third quartile of the ghosting of \ours{} (run 3), and the \hotelsim{} hotel at the median. The saved point maps of ABot-Recon cover only the centre of each frame.}
\label{fig:twinscolor}
\end{figure*}

\begin{figure*}[!htb]
\centering
\includegraphics[width=\textwidth]{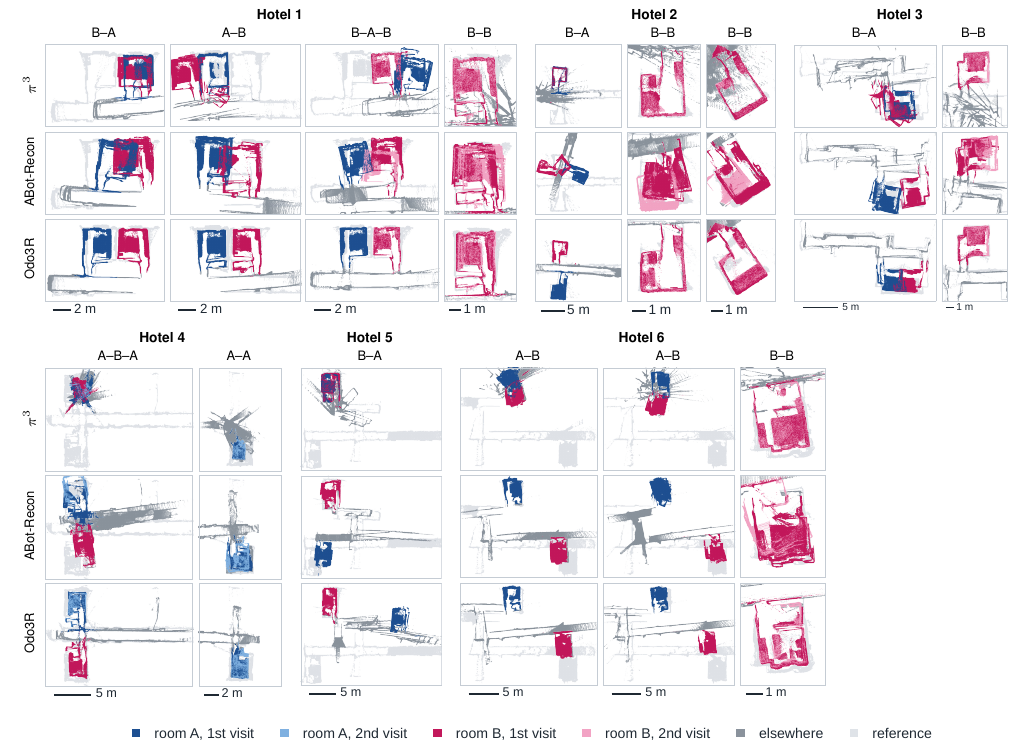}
\caption{\textbf{Whole recordings that \cref{fig:hotelpc} does not show}, drawn as there over a light grey RGB-D reference. A--A and B--B are walks that leave a room and return to it. Methods are aligned on the first visit, but in the B--A recording of hotel 3, where it does not fix the scale, on all keyframes. For hotel 6, we show the two A--B passes on either side of its sensor dropout.}
\label{fig:hotelall}
\end{figure*}

\begin{figure*}[!htb]
\centering
\includegraphics[width=0.8\textwidth]{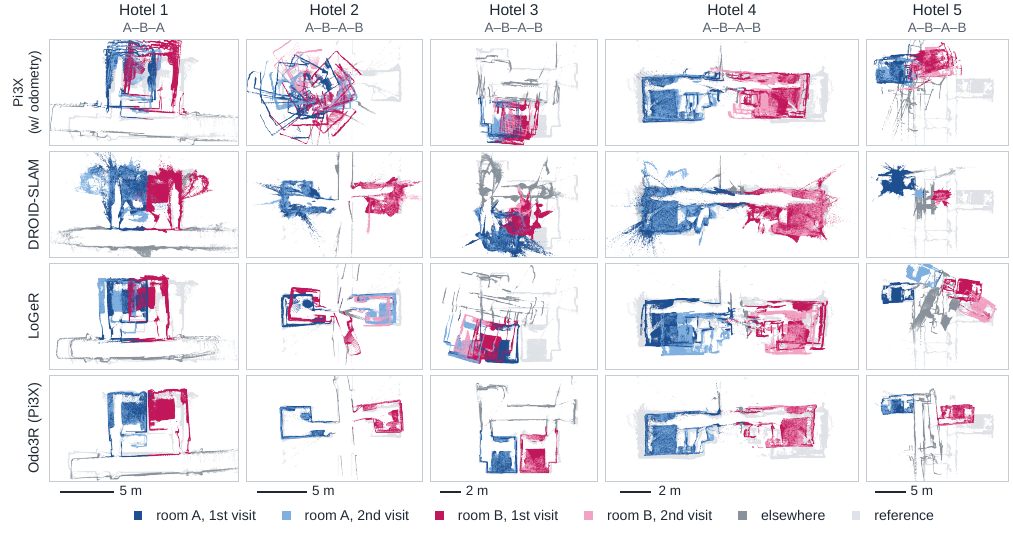}
\caption{\textbf{Further methods on the clips of \cref{fig:hotelpc}}, drawn as in \cref{fig:hotelall}. DROID-SLAM is drawn with all its points, as it is scored. With the same odometry, Pi3X merges rooms or displaces the second visit in most hotels; \oursOn{Pi3X} does neither, but places room B too near in hotels 1 and 5.}
\label{fig:hotelothers}
\end{figure*}

\begin{figure*}[!htb]
\centering
\includegraphics[width=0.9\textwidth]{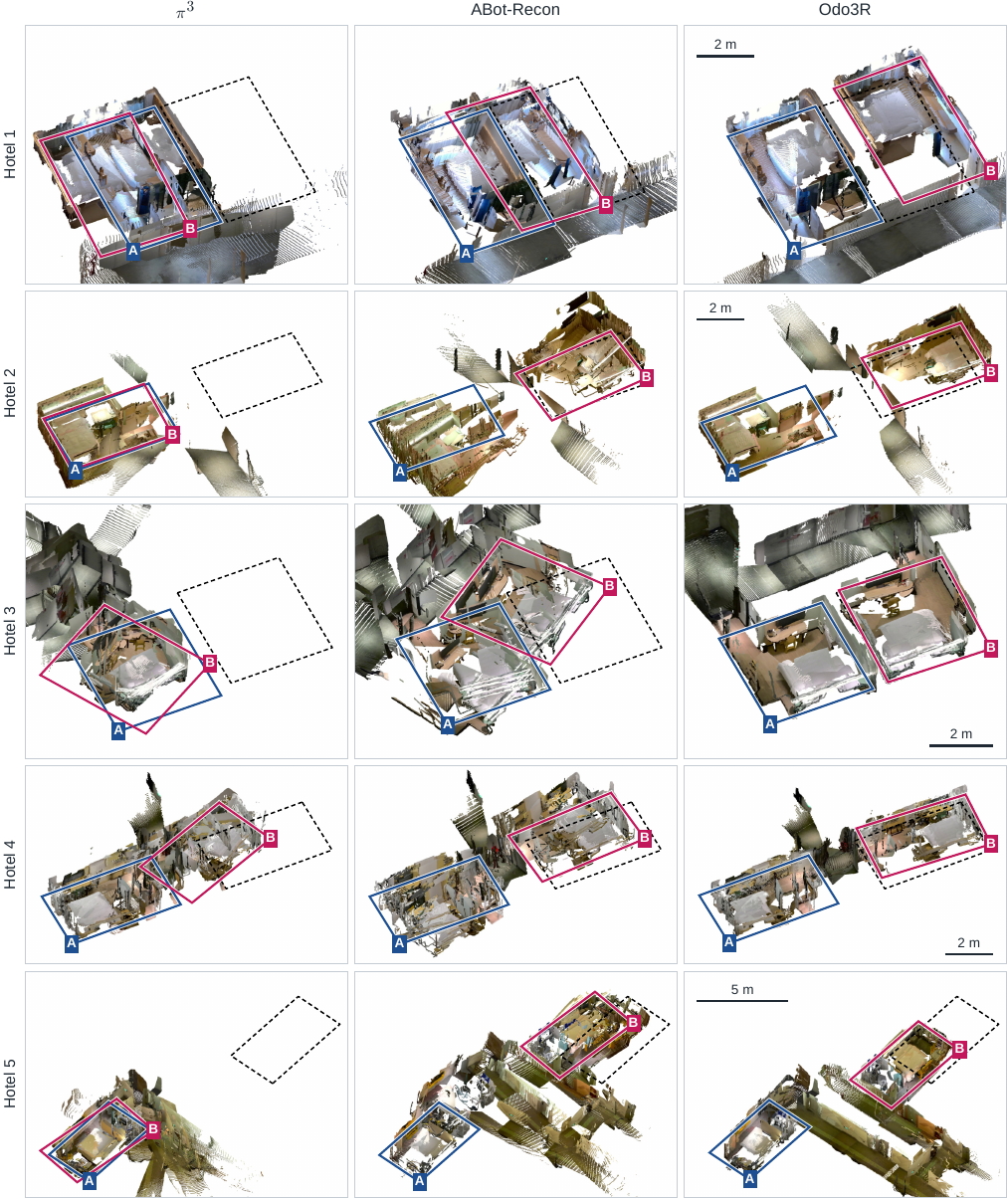}
\caption{\textbf{The clips of \cref{fig:hotelpc} in the colours of the video}, drawn as in \cref{fig:twinscolor}. \pithree{} merges the rooms except in hotel 4, ABot-Recon reconstructs revisited rooms twice, and \ours{} does neither.}
\label{fig:hotelcolor}
\end{figure*}

\Cref{fig:twinscolor} shows clips of the two rendered benchmarks.
For \hotelreal{}, \cref{fig:hotelall} shows every whole recording that \cref{fig:hotelpc} does not show, \cref{fig:hotelothers} further methods, and \cref{fig:hotelcolor} the clips of \cref{fig:hotelpc} in the colours of the video.
\ours{} does not place every room correctly, however. For example, in the B--A recording of hotel 5, where the odometry misjudges a turn, the second room lies on the wrong side, and in that of hotel 3, the two rooms lie too close together (\cref{fig:hotelall}).


\begin{thebibliography}{70}
\providecommand{\natexlab}[1]{#1}
\providecommand{\url}[1]{\texttt{#1}}
\expandafter\ifx\csname urlstyle\endcsname\relax
  \providecommand{\doi}[1]{doi: #1}\else
  \providecommand{\doi}{doi: \begingroup \urlstyle{rm}\Url}\fi

\bibitem[{ambientCG}(2025)]{ambientcg}
{ambientCG}.
\newblock {ambientCG}: free public-domain ({CC0}) materials.
\newblock \url{https://ambientcg.com}, 2025.

\bibitem[Barath et~al.(2020)Barath, Noskova, Ivashechkin, and
  Matas]{barath2020magsacpp}
Barath, D., Noskova, J., Ivashechkin, M., and Matas, J.
\newblock {MAGSAC++, a Fast, Reliable and Accurate Robust Estimator}.
\newblock In \emph{IEEE/CVF Conference on Computer Vision and Pattern
  Recognition (CVPR)}, pp.\  1301--1309, 2020.
\newblock \doi{10.1109/CVPR42600.2020.00138}.

\bibitem[Baruch et~al.(2021)Baruch, Chen, Dehghan, Dimry, Feigin, Fu, Gebauer,
  Joffe, Kurz, Schwartz, and Shulman]{baruch2021arkitscenes}
Baruch, G., Chen, Z., Dehghan, A., Dimry, T., Feigin, Y., Fu, P., Gebauer, T.,
  Joffe, B., Kurz, D., Schwartz, A., and Shulman, E.
\newblock {ARKitScenes: A Diverse Real-World Dataset For 3D Indoor Scene
  Understanding Using Mobile RGB-D Data}.
\newblock In \emph{NeurIPS Datasets and Benchmarks Track}, 2021.

\bibitem[Brachmann et~al.(2017)Brachmann, Krull, Nowozin, Shotton, Michel,
  Gumhold, and Rother]{brachmann2017dsac}
Brachmann, E., Krull, A., Nowozin, S., Shotton, J., Michel, F., Gumhold, S.,
  and Rother, C.
\newblock {DSAC} -- differentiable {RANSAC} for camera localization.
\newblock In \emph{IEEE Conference on Computer Vision and Pattern Recognition
  (CVPR)}, 2017.

\bibitem[Bratuli{\'c} et~al.(2025)Bratuli{\'c}, Mittal, Brox, and
  Rupprecht]{bratulic2025geometric}
Bratuli{\'c}, J., Mittal, S., Brox, T., and Rupprecht, C.
\newblock {On Geometric Understanding and Learned Priors in Feed-forward 3D
  Reconstruction Models}.
\newblock \emph{arXiv preprint arXiv:2512.11508}, 2025.

\bibitem[Cabon et~al.(2025)Cabon, Stoffl, Antsfeld, Csurka, Chidlovskii,
  Revaud, and Leroy]{cabon2025must3r}
Cabon, Y., Stoffl, L., Antsfeld, L., Csurka, G., Chidlovskii, B., Revaud, J.,
  and Leroy, V.
\newblock {MUSt3R: Multi-view Network for Stereo 3D Reconstruction}.
\newblock In \emph{IEEE/CVF Conference on Computer Vision and Pattern
  Recognition (CVPR)}, 2025.

\bibitem[Cai et~al.(2023)Cai, Tung, Wang, Averbuch-Elor, Hariharan, and
  Snavely]{cai2023doppelgangers}
Cai, R., Tung, J., Wang, Q., Averbuch-Elor, H., Hariharan, B., and Snavely, N.
\newblock {Doppelgangers: Learning to Disambiguate Images of Similar
  Structures}.
\newblock In \emph{IEEE/CVF International Conference on Computer Vision
  (ICCV)}, 2023.

\bibitem[Campos et~al.(2021)Campos, Elvira, Rodr{\'i}guez, Montiel, and
  Tard{\'o}s]{campos2021orbslam3}
Campos, C., Elvira, R., Rodr{\'i}guez, J. J.~G., Montiel, J. M.~M., and
  Tard{\'o}s, J.~D.
\newblock {ORB-SLAM3: An Accurate Open-Source Library for Visual,
  Visual-Inertial and Multi-Map SLAM}.
\newblock \emph{IEEE Transactions on Robotics}, 2021.
\newblock \doi{10.1109/TRO.2021.3075644}.

\bibitem[Chen et~al.(2026{\natexlab{a}})Chen, Southall, Xiao, Teng, Xiong, Fu,
  Ouyang, Minhas, Samarasekera, Kumar, and Zhao]{chen2026xdg}
Chen, G., Southall, B., Xiao, H., Teng, W., Xiong, H., Fu, T., Ouyang, J.,
  Minhas, K.~S., Samarasekera, S., Kumar, R., and Zhao, Y.
\newblock {XDG: Accelerated Visual Disambiguation}.
\newblock \emph{arXiv preprint arXiv:2608.29733}, 2026{\natexlab{a}}.

\bibitem[Chen et~al.(2026{\natexlab{b}})Chen, Gao, Zhang, Chen, Cheng, Sun, Hu,
  Xue, Zhu, Shen, Yao, and Xu]{chen2026lingbotmap}
Chen, L.-Z., Gao, J., Zhang, S., Chen, Y., Cheng, K.~L., Sun, Y., Hu, L., Xue,
  N., Zhu, X., Shen, Y., Yao, Y., and Xu, Y.
\newblock {LingBot-Map: Geometric Context Transformer for Streaming 3D
  Reconstruction}.
\newblock \emph{arXiv preprint arXiv:2604.14141}, 2026{\natexlab{b}}.

\bibitem[Chen et~al.(2026{\natexlab{c}})Chen, Hu, Han, Xu, Ji, Zhu, Yu, Zhang,
  Chen, Ding, Zang, Li, Ma, and Zhu]{chen2026hdvggt}
Chen, T., Hu, Y., Han, Y., Xu, H., Ji, D., Zhu, Q., Yu, C., Zhang, X., Chen,
  C., Ding, C., Zang, Y., Li, X., Ma, J., and Zhu, L.
\newblock {HD-VGGT: High-Resolution Visual Geometry Transformer}.
\newblock \emph{arXiv preprint arXiv:2603.27222}, 2026{\natexlab{c}}.

\bibitem[Chen et~al.(2026{\natexlab{d}})Chen, Chen, Gao, Dong, Yao, Xue, Zhu,
  Shen, and Xu]{lingbotmap2_2026}
Chen, Y., Chen, L.-Z., Gao, J., Dong, J., Yao, Y., Xue, N., Zhu, X., Shen, Y.,
  and Xu, Y.
\newblock {Reconsolidatable Streaming 3D Reconstruction}.
\newblock \emph{arXiv preprint arXiv:2611.36099}, 2026{\natexlab{d}}.

\bibitem[Choe et~al.(2027)Choe, Lee, Lee, Sung, and Kim]{scale2026}
Choe, C., Lee, J., Lee, S., Sung, N., and Kim, C.
\newblock {SCALE: Correcting Scale Drift with Contamination-Agnostic Loop
  Closure in Geometric Foundation-Model SLAM}.
\newblock In \emph{AAAI Conference on Artificial Intelligence (AAAI)}, 2027.

\bibitem[Darcet et~al.(2024)Darcet, Oquab, Mairal, and
  Bojanowski]{darcet2024registers}
Darcet, T., Oquab, M., Mairal, J., and Bojanowski, P.
\newblock {Vision Transformers Need Registers}.
\newblock In \emph{International Conference on Learning Representations
  (ICLR)}, 2024.

\bibitem[Deng et~al.(2026)Deng, Ti, Xu, Yang, and Xie]{deng2026vggtlong}
Deng, K., Ti, Z., Xu, J., Yang, J., and Xie, J.
\newblock {VGGT-Long: Chunk it, Loop it, Align it -- Pushing VGGT's Limits on
  Kilometer-scale Long RGB Sequences}.
\newblock In \emph{IEEE International Conference on Robotics and Automation
  (ICRA)}, 2026.

\bibitem[Han et~al.(2026)Han, Xiong, Liu, Shi, Wu, Guo, Xu, Zhang, and
  Qian]{han2026abotrecon}
Han, J., Xiong, J., Liu, Y., Shi, L., Wu, C., Guo, N., Xu, M., Zhang, H., and
  Qian, M.
\newblock {Revisiting Local Context for Long-Horizon Streaming 3D
  Reconstruction}.
\newblock \emph{arXiv preprint arXiv:2608.27529}, 2026.

\bibitem[Heinly et~al.(2014)Heinly, Dunn, and Frahm]{heinly2014correcting}
Heinly, J., Dunn, E., and Frahm, J.-M.
\newblock {Correcting for Duplicate Scene Structure in Sparse 3D
  Reconstruction}.
\newblock In \emph{European Conference on Computer Vision (ECCV)}, pp.\
  780--795, 2014.
\newblock \doi{10.1007/978-3-319-10593-2_51}.

\bibitem[Hu et~al.(2026)Hu, Aiersilan, Xia, and Wuwu]{pictorialbias2026}
Hu, Y., Aiersilan, A., Xia, S.-J., and Wuwu, Q.
\newblock {Pictorial Bias in Two-View Feed-Forward 3D Reconstruction}.
\newblock \emph{arXiv preprint arXiv:2612.14400}, 2026.

\bibitem[Huber(1964)]{huber1964}
Huber, P.~J.
\newblock {Robust Estimation of a Location Parameter}.
\newblock \emph{The Annals of Mathematical Statistics}, 35\penalty0
  (1):\penalty0 73--101, 1964.
\newblock \doi{10.1214/aoms/1177703732}.

\bibitem[Jang et~al.(2025)Jang, Weinzaepfel, Leroy, Agapito, and
  Revaud]{jang2025pow3r}
Jang, W., Weinzaepfel, P., Leroy, V., Agapito, L., and Revaud, J.
\newblock {Pow3R: Empowering Unconstrained 3D Reconstruction with Camera and
  Scene Priors}.
\newblock In \emph{IEEE/CVF Conference on Computer Vision and Pattern
  Recognition (CVPR)}, 2025.

\bibitem[Jiang et~al.(2012)Jiang, Tan, and Cheong]{jiang2012seeing}
Jiang, N., Tan, P., and Cheong, L.-F.
\newblock {Seeing Double without Confusion: Structure-from-Motion in Highly
  Ambiguous Scenes}.
\newblock In \emph{IEEE Conference on Computer Vision and Pattern Recognition
  (CVPR)}, pp.\  1458--1465, 2012.
\newblock \doi{10.1109/CVPR.2012.6247834}.

\bibitem[Keetha et~al.(2026)Keetha, Müller, Schönberger, Porzi, Zhang,
  Fischer, Knapitsch, Zauss, Weber, Antunes, Luiten, Lopez-Antequera, Bulò,
  Richardt, Ramanan, Scherer, and Kontschieder]{keetha2025mapanything}
Keetha, N., Müller, N., Schönberger, J., Porzi, L., Zhang, Y., Fischer, T.,
  Knapitsch, A., Zauss, D., Weber, E., Antunes, N., Luiten, J.,
  Lopez-Antequera, M., Bulò, S.~R., Richardt, C., Ramanan, D., Scherer, S.,
  and Kontschieder, P.
\newblock {MapAnything: Universal Feed-Forward Metric 3D Reconstruction}.
\newblock In \emph{International Conference on 3D Vision (3DV)}, 2026.

\bibitem[Kerbl et~al.(2023)Kerbl, Kopanas, Leimk{\"u}hler, and
  Drettakis]{kerbl2023gaussians}
Kerbl, B., Kopanas, G., Leimk{\"u}hler, T., and Drettakis, G.
\newblock {3D Gaussian Splatting for Real-Time Radiance Field Rendering}.
\newblock \emph{ACM Transactions on Graphics}, 42\penalty0 (4):\penalty0 1--14,
  2023.
\newblock \doi{10.1145/3592433}.

\bibitem[Khafizov et~al.(2025)Khafizov, Komarichev, Rakhimov, Wonka, and
  Burnaev]{khafizov2025gcut3r}
Khafizov, R., Komarichev, A., Rakhimov, R., Wonka, P., and Burnaev, E.
\newblock {G-CUT3R: Guided 3D Reconstruction with Camera and Depth Prior
  Integration}.
\newblock \emph{arXiv preprint arXiv:2508.11379}, 2025.

\bibitem[Khafizov et~al.(2027)Khafizov, Komarichev, Rakhimov, Zaitsev, Wonka,
  and Burnaev]{robust3r2026}
Khafizov, R., Komarichev, A., Rakhimov, R., Zaitsev, M., Wonka, P., and
  Burnaev, E.
\newblock {Robust3R: Feed-Forward 3D Reconstruction from Unreliable Multimodal
  Data}.
\newblock In \emph{AAAI Conference on Artificial Intelligence (AAAI)}, 2027.

\bibitem[Khanna et~al.(2024)Khanna, Mao, Jiang, Haresh, Shacklett, Batra,
  Clegg, Undersander, Chang, and Savva]{khanna2024hssd}
Khanna, M., Mao, Y., Jiang, H., Haresh, S., Shacklett, B., Batra, D., Clegg,
  A., Undersander, E., Chang, A.~X., and Savva, M.
\newblock {Habitat Synthetic Scenes Dataset (HSSD-200): An Analysis of 3D Scene
  Scale and Realism Tradeoffs for ObjectGoal Navigation}.
\newblock In \emph{IEEE/CVF Conference on Computer Vision and Pattern
  Recognition (CVPR)}, 2024.

\bibitem[Lajoie et~al.(2019)Lajoie, Hu, Beltrame, and Carlone]{lajoie2019dcgm}
Lajoie, P.-Y., Hu, S., Beltrame, G., and Carlone, L.
\newblock {Modeling Perceptual Aliasing in SLAM via Discrete-Continuous
  Graphical Models}.
\newblock \emph{IEEE Robotics and Automation Letters}, 2019.

\bibitem[Leroy et~al.(2024)Leroy, Cabon, and Revaud]{leroy2024mast3r}
Leroy, V., Cabon, Y., and Revaud, J.
\newblock {Grounding Image Matching in 3D with MASt3R}.
\newblock In \emph{European Conference on Computer Vision (ECCV)}, 2024.

\bibitem[Li et~al.(2025)Li, Yi, Liu, Gao, Ma, and Kanazawa]{li2025prope}
Li, R., Yi, B., Liu, J., Gao, H., Ma, Y., and Kanazawa, A.
\newblock {Cameras as Relative Positional Encoding}.
\newblock In \emph{Advances in Neural Information Processing Systems
  (NeurIPS)}, 2025.

\bibitem[Li et~al.(2026)Li, Xiangli, Averbuch-Elor, Snavely, and
  Cai]{li2026longtail}
Li, Y., Xiangli, Y., Averbuch-Elor, H., Snavely, N., and Cai, R.
\newblock {Long-tail Internet Photo Reconstruction}.
\newblock \emph{arXiv preprint arXiv:2604.22714}, 2026.

\bibitem[Lin et~al.(2025)Lin, Chen, Liew, Chen, Li, Shi, Feng, and
  Kang]{lin2025da3}
Lin, H., Chen, S., Liew, J., Chen, D.~Y., Li, Z., Shi, G., Feng, J., and Kang,
  B.
\newblock {Depth Anything 3: Recovering the Visual Space from Any Views}.
\newblock \emph{arXiv preprint arXiv:2511.10647}, 2025.

\bibitem[Liu et~al.(2026{\natexlab{a}})Liu, Dong, Han, Ma, Yang, and
  Chen]{slam3rv2_2026}
Liu, Y., Dong, S., Han, J., Ma, Y., Yang, Y., and Chen, B.
\newblock {SLAM3R-V2: Globally Consistent Dense SLAM from Monocular RGB
  Videos}.
\newblock \emph{arXiv preprint arXiv:2612.05911}, 2026{\natexlab{a}}.

\bibitem[Liu et~al.(2026{\natexlab{b}})Liu, Min, Wang, Wu, Wang, Yuan, Luo, and
  Guo]{liu2026worldmirror}
Liu, Y., Min, Z., Wang, Z., Wu, J., Wang, T., Yuan, Y., Luo, Y., and Guo, C.
\newblock {WorldMirror: Universal 3D World Reconstruction with Any-Prior
  Prompting}.
\newblock In \emph{International Conference on Machine Learning (ICML)},
  2026{\natexlab{b}}.

\bibitem[Lowe(2004)]{lowe2004sift}
Lowe, D.~G.
\newblock {Distinctive Image Features from Scale-Invariant Keypoints}.
\newblock \emph{International Journal of Computer Vision}, 60\penalty0
  (2):\penalty0 91--110, 2004.
\newblock \doi{10.1023/B:VISI.0000029664.99615.94}.

\bibitem[Lowry et~al.(2016)Lowry, S{\"u}nderhauf, Newman, Leonard, Cox, Corke,
  and Milford]{lowry2016vpr}
Lowry, S., S{\"u}nderhauf, N., Newman, P., Leonard, J.~J., Cox, D., Corke, P.,
  and Milford, M.~J.
\newblock {Visual Place Recognition: A Survey}.
\newblock \emph{IEEE Transactions on Robotics}, 32\penalty0 (1):\penalty0
  1--19, 2016.
\newblock \doi{10.1109/TRO.2015.2496823}.

\bibitem[Maggio \& Carlone(2026)Maggio and Carlone]{maggio2026vggtslam2}
Maggio, D. and Carlone, L.
\newblock {VGGT-SLAM 2.0: Real-time Dense Feed-forward Scene Reconstruction}.
\newblock \emph{arXiv preprint arXiv:2601.19887}, 2026.

\bibitem[Maggio et~al.(2025)Maggio, Lim, and Carlone]{maggio2025vggtslam}
Maggio, D., Lim, H., and Carlone, L.
\newblock {VGGT-SLAM: Dense RGB SLAM Optimized on the SL(4) Manifold}.
\newblock In \emph{Advances in Neural Information Processing Systems
  (NeurIPS)}, 2025.

\bibitem[Miyato et~al.(2024)Miyato, Jaeger, Welling, and Geiger]{miyato2024gta}
Miyato, T., Jaeger, B., Welling, M., and Geiger, A.
\newblock {GTA: A Geometry-Aware Attention Mechanism for Multi-View
  Transformers}.
\newblock In \emph{International Conference on Learning Representations
  (ICLR)}, 2024.

\bibitem[Mur-Artal \& Tard{\'o}s(2017)Mur-Artal and
  Tard{\'o}s]{murartal2017orbslam2}
Mur-Artal, R. and Tard{\'o}s, J.~D.
\newblock {ORB-SLAM2: an Open-Source SLAM System for Monocular, Stereo and
  RGB-D Cameras}.
\newblock \emph{IEEE Transactions on Robotics}, 2017.

\bibitem[Murai et~al.(2025)Murai, Dexheimer, and Davison]{murai2025mast3rslam}
Murai, R., Dexheimer, E., and Davison, A.~J.
\newblock {MASt3R-SLAM: Real-Time Dense SLAM with 3D Reconstruction Priors}.
\newblock In \emph{IEEE/CVF Conference on Computer Vision and Pattern
  Recognition (CVPR)}, 2025.

\bibitem[Olson(2011)]{olson2011apriltag}
Olson, E.
\newblock {AprilTag: A Robust and Flexible Visual Fiducial System}.
\newblock In \emph{IEEE International Conference on Robotics and Automation
  (ICRA)}, pp.\  3400--3407, 2011.
\newblock \doi{10.1109/ICRA.2011.5979561}.

\bibitem[Oquab et~al.(2024)Oquab, Darcet, Moutakanni, Vo, Szafraniec, Khalidov,
  Fernandez, Haziza, Massa, El-Nouby, Assran, Ballas, Galuba, Howes, Huang, Li,
  Misra, Rabbat, Sharma, Synnaeve, Xu, Jegou, Mairal, Labatut, Joulin, and
  Bojanowski]{oquab2024dinov2}
Oquab, M., Darcet, T., Moutakanni, T., Vo, H., Szafraniec, M., Khalidov, V.,
  Fernandez, P., Haziza, D., Massa, F., El-Nouby, A., Assran, M., Ballas, N.,
  Galuba, W., Howes, R., Huang, P.-Y., Li, S.-W., Misra, I., Rabbat, M.,
  Sharma, V., Synnaeve, G., Xu, H., Jegou, H., Mairal, J., Labatut, P., Joulin,
  A., and Bojanowski, P.
\newblock {DINOv2: Learning Robust Visual Features without Supervision}.
\newblock \emph{Transactions on Machine Learning Research}, 2024.

\bibitem[Pan et~al.(2026)Pan, Sch{\"o}nberger, and Pollefeys]{pan2026globalsfm}
Pan, L., Sch{\"o}nberger, J., and Pollefeys, M.
\newblock {Global Structure-from-Motion Meets Feedforward Reconstruction}.
\newblock In \emph{IEEE/CVF Conference on Computer Vision and Pattern
  Recognition (CVPR)}, 2026.

\bibitem[Peng et~al.(2025)Peng, Li, Dai, Lan, Luo, Qi, Zhang, Zhan, Zhang, Xu,
  and Liu]{peng2026omnivggt}
Peng, H., Li, H., Dai, Y., Lan, Y., Luo, Y., Qi, T., Zhang, Z., Zhan, Y.,
  Zhang, J., Xu, W., and Liu, Z.
\newblock {OmniVGGT: Omni-Modality Driven Visual Geometry Grounded
  Transformer}.
\newblock \emph{arXiv preprint arXiv:2511.10560}, 2025.

\bibitem[{Poly Haven}(2025)]{polyhaven}
{Poly Haven}.
\newblock {Poly Haven}: free public-domain ({CC0}) assets.
\newblock \url{https://polyhaven.com}, 2025.

\bibitem[Ramakrishnan et~al.(2021)Ramakrishnan, Gokaslan, Wijmans, Maksymets,
  Clegg, Turner, Undersander, Galuba, Westbury, Chang, Savva, Zhao, and
  Batra]{ramakrishnan2021hm3d}
Ramakrishnan, S.~K., Gokaslan, A., Wijmans, E., Maksymets, O., Clegg, A.,
  Turner, J., Undersander, E., Galuba, W., Westbury, A., Chang, A.~X., Savva,
  M., Zhao, Y., and Batra, D.
\newblock {Habitat-Matterport 3D Dataset (HM3D): 1000 Large-scale 3D
  Environments for Embodied AI}.
\newblock In \emph{NeurIPS Datasets and Benchmarks Track}, 2021.

\bibitem[Roberts et~al.(2011)Roberts, Sinha, Szeliski, and
  Steedly]{roberts2011duplicate}
Roberts, R., Sinha, S.~N., Szeliski, R., and Steedly, D.
\newblock {Structure from Motion for Scenes with Large Duplicate Structures}.
\newblock In \emph{IEEE Conference on Computer Vision and Pattern Recognition
  (CVPR)}, 2011.
\newblock \doi{10.1109/CVPR.2011.5995549}.

\bibitem[Sarlin et~al.(2022)Sarlin, Dusmanu, Schönberger, Speciale, Gruber,
  Larsson, Miksik, and Pollefeys]{sarlin2022lamar}
Sarlin, P.-E., Dusmanu, M., Schönberger, J.~L., Speciale, P., Gruber, L.,
  Larsson, V., Miksik, O., and Pollefeys, M.
\newblock {LaMAR: Benchmarking Localization and Mapping for Augmented Reality}.
\newblock In \emph{European Conference on Computer Vision (ECCV)}, 2022.

\bibitem[Sch{\"o}ps et~al.(2019)Sch{\"o}ps, Sattler, and
  Pollefeys]{schops2019badslam}
Sch{\"o}ps, T., Sattler, T., and Pollefeys, M.
\newblock {BAD SLAM}: Bundle adjusted direct {RGB-D} {SLAM}.
\newblock In \emph{IEEE/CVF Conference on Computer Vision and Pattern
  Recognition (CVPR)}, 2019.

\bibitem[Shao et~al.(2026{\natexlab{a}})Shao, Cao, Zhai, Wu, Li, Nguyen, Hu,
  Li, Liang, Li, and Huang]{cosphere2026}
Shao, Q., Cao, Z., Zhai, S., Wu, T., Li, Z., Nguyen, A., Hu, L., Li, X., Liang,
  H., Li, L., and Huang, B.
\newblock {CoSphere-SLAM: Multi-Agent Panoramic Gaussian Splatting SLAM with
  Spherical Loop Closure}.
\newblock \emph{arXiv preprint arXiv:2611.22235}, 2026{\natexlab{a}}.

\bibitem[Shao et~al.(2026{\natexlab{b}})Shao, Liu, Zhang, Tang, Yadav,
  Chellappa, and Peng]{shao2026mge}
Shao, Z., Liu, X., Zhang, Z., Tang, Y., Yadav, A., Chellappa, R., and Peng, C.
\newblock {Less Context, Better Geometry: Masked Geometric Encoder for Robust
  3D Foundation Models}.
\newblock \emph{arXiv preprint arXiv:2610.06813}, 2026{\natexlab{b}}.

\bibitem[Shih et~al.(2026)Shih, Su, Zou, Xiang, Zhu, Casser, Curless,
  Kalenichenko, Tan, and Anguelov]{shih2026ffvo}
Shih, M.-L., Su, S.-Y., Zou, Y., Xiang, H., Zhu, H., Casser, V., Curless, B.,
  Kalenichenko, D., Tan, M., and Anguelov, D.
\newblock {FFVO: A Feedforward Pose Decoder for Long-Horizon Visual Odometry}.
\newblock \emph{arXiv preprint arXiv:2609.13733}, 2026.

\bibitem[Shotton et~al.(2013)Shotton, Glocker, Zach, Izadi, Criminisi, and
  Fitzgibbon]{shotton2013scene}
Shotton, J., Glocker, B., Zach, C., Izadi, S., Criminisi, A., and Fitzgibbon,
  A.
\newblock {Scene Coordinate Regression Forests for Camera Relocalization in
  RGB-D Images}.
\newblock In \emph{IEEE Conference on Computer Vision and Pattern Recognition
  (CVPR)}, 2013.

\bibitem[Sturm et~al.(2012)Sturm, Engelhard, Endres, Burgard, and
  Cremers]{sturm2012tum}
Sturm, J., Engelhard, N., Endres, F., Burgard, W., and Cremers, D.
\newblock {A Benchmark for the Evaluation of RGB-D SLAM Systems}.
\newblock In \emph{IEEE/RSJ International Conference on Intelligent Robots and
  Systems (IROS)}, 2012.

\bibitem[Teed \& Deng(2021)Teed and Deng]{teed2021droid}
Teed, Z. and Deng, J.
\newblock {DROID-SLAM: Deep Visual SLAM for Monocular, Stereo, and RGB-D
  Cameras}.
\newblock In \emph{Advances in Neural Information Processing Systems
  (NeurIPS)}, 2021.

\bibitem[Wang \& Agapito(2025)Wang and Agapito]{wang2025spann3r}
Wang, H. and Agapito, L.
\newblock {3D Reconstruction with Spatial Memory}.
\newblock In \emph{International Conference on 3D Vision (3DV)}, 2025.

\bibitem[Wang et~al.(2025{\natexlab{a}})Wang, Chen, Karaev, Vedaldi, Rupprecht,
  and Novotny]{wang2025vggt}
Wang, J., Chen, M., Karaev, N., Vedaldi, A., Rupprecht, C., and Novotny, D.
\newblock {VGGT: Visual Geometry Grounded Transformer}.
\newblock In \emph{IEEE/CVF Conference on Computer Vision and Pattern
  Recognition (CVPR)}, 2025{\natexlab{a}}.

\bibitem[Wang et~al.(2025{\natexlab{b}})Wang, Zhang, Holynski, Efros, and
  Kanazawa]{wang2025cut3r}
Wang, Q., Zhang, Y., Holynski, A., Efros, A.~A., and Kanazawa, A.
\newblock {Continuous 3D Perception Model with Persistent State}.
\newblock In \emph{IEEE/CVF Conference on Computer Vision and Pattern
  Recognition (CVPR)}, 2025{\natexlab{b}}.

\bibitem[Wang et~al.(2024)Wang, Leroy, Cabon, Chidlovskii, and
  Revaud]{wang2024dust3r}
Wang, S., Leroy, V., Cabon, Y., Chidlovskii, B., and Revaud, J.
\newblock {DUSt3R: Geometric 3D Vision Made Easy}.
\newblock In \emph{IEEE/CVF Conference on Computer Vision and Pattern
  Recognition (CVPR)}, 2024.

\bibitem[Wang et~al.(2025{\natexlab{c}})Wang, Zhou, Zhu, Chang, Zhou, Li, Chen,
  Pang, Shen, and He]{pi3x2025}
Wang, Y., Zhou, J., Zhu, H., Chang, W., Zhou, Y., Li, Z., Chen, J., Pang, J.,
  Shen, C., and He, T.
\newblock {Pi3X}.
\newblock \url{https://github.com/yyfz/Pi3}, 2025{\natexlab{c}}.
\newblock Model release in the $\pi^3$ code repository, 28 December 2025.

\bibitem[Wang et~al.(2026)Wang, Zhou, Zhu, Chang, Zhou, Li, Chen, Pang, Shen,
  and He]{wang2025pi3}
Wang, Y., Zhou, J., Zhu, H., Chang, W., Zhou, Y., Li, Z., Chen, J., Pang, J.,
  Shen, C., and He, T.
\newblock {$\pi^3$: Permutation-Equivariant Visual Geometry Learning}.
\newblock In \emph{International Conference on Learning Representations
  (ICLR)}, 2026.

\bibitem[Wilson \& Snavely(2013)Wilson and Snavely]{wilson2013network}
Wilson, K. and Snavely, N.
\newblock {Network Principles for SfM: Disambiguating Repeated Structures with
  Local Context}.
\newblock In \emph{IEEE International Conference on Computer Vision (ICCV)},
  pp.\  513--520, 2013.
\newblock \doi{10.1109/ICCV.2013.69}.

\bibitem[Wu et~al.(2026{\natexlab{a}})Wu, Ding, Gao, Ding, Ju, and
  Qian]{geopilot2026}
Wu, Q., Ding, Y., Gao, G., Ding, W., Ju, H., and Qian, J.
\newblock {GeoPilot: Pretrained Geometry Transformers as Endpoint Predictors
  for Iterative 3D Reconstruction}.
\newblock \emph{arXiv preprint arXiv:2612.22227}, 2026{\natexlab{a}}.

\bibitem[Wu et~al.(2026{\natexlab{b}})Wu, Guo, Liu, and Li]{wu2026vpggt}
Wu, Y., Guo, J., Liu, Y., and Li, Z.
\newblock {Deep Prior Learning for Embodied Perception}.
\newblock \emph{arXiv preprint arXiv:2610.05531}, 2026{\natexlab{b}}.

\bibitem[Xiangli et~al.(2025)Xiangli, Cai, Chen, Byrne, and
  Snavely]{xiangli2025doppelgangerspp}
Xiangli, Y., Cai, R., Chen, H., Byrne, J., and Snavely, N.
\newblock {Doppelgangers++: Improved Visual Disambiguation with Geometric 3D
  Features}.
\newblock In \emph{IEEE/CVF Conference on Computer Vision and Pattern
  Recognition (CVPR)}, 2025.

\bibitem[Yang et~al.(2025)Yang, Sax, Liang, Henaff, Tang, Cao, Chai, Meier, and
  Feiszli]{yang2025fast3r}
Yang, J., Sax, A., Liang, K.~J., Henaff, M., Tang, H., Cao, A., Chai, J.,
  Meier, F., and Feiszli, M.
\newblock {Fast3R: Towards 3D Reconstruction of 1000+ Images in One Forward
  Pass}.
\newblock In \emph{IEEE/CVF Conference on Computer Vision and Pattern
  Recognition (CVPR)}, 2025.

\bibitem[Yeshwanth et~al.(2023)Yeshwanth, Liu, Nie{\ss}ner, and
  Dai]{yeshwanth2023scannetpp}
Yeshwanth, C., Liu, Y.-C., Nie{\ss}ner, M., and Dai, A.
\newblock {ScanNet++: A High-Fidelity Dataset of 3D Indoor Scenes}.
\newblock In \emph{IEEE/CVF International Conference on Computer Vision
  (ICCV)}, 2023.

\bibitem[Zhan et~al.(2026)Zhan, Li, and Li]{parallax2026}
Zhan, Z., Li, X., and Li, R.
\newblock {Picture over Parallax: A Cue-Conflict Study of Feed-Forward 3D
  Reconstruction Models}.
\newblock \emph{arXiv preprint arXiv:2612.03965}, 2026.

\bibitem[Zhang et~al.(2026)Zhang, Herrmann, Hur, Sun, Yang, Cole, Darrell, and
  Sun]{zhang2026loger}
Zhang, J., Herrmann, C., Hur, J., Sun, C., Yang, M.-H., Cole, F., Darrell, T.,
  and Sun, D.
\newblock {LoGeR: Long-Context Geometric Reconstruction with Hybrid Memory}.
\newblock \emph{arXiv preprint arXiv:2603.03269}, 2026.

\bibitem[Zhou et~al.(2026)Zhou, Wu, Dave, and Samaras]{zhou2026tco}
Zhou, L., Wu, H., Dave, A., and Samaras, D.
\newblock {Learning 3D Reconstruction with Priors in Test Time}.
\newblock In \emph{IEEE/CVF Conference on Computer Vision and Pattern
  Recognition (CVPR)}, 2026.

\end{thebibliography}
\end{document}